\documentclass[letterpaper]{article} 
\usepackage{aaai2027}  
\usepackage[hyphens]{url}  
\usepackage{graphicx} 
\usepackage{natbib}  
\usepackage{caption} 
\usepackage{booktabs}
\usepackage{array}
\usepackage{multirow}
\usepackage{amsmath}
\usepackage{amssymb}
\usepackage{algorithm}
\usepackage{algorithmic}

\title{FuseCorrect: Beyond Pointwise Recovery for Layer-Pruned LLMs via Causal Token-Graph Unrolling}

\author{
    Jie Wang\textsuperscript{\rm 1}, Longyi Liu\textsuperscript{\rm 1}, Hongxiang Peng\textsuperscript{\rm 1}, Jun Wu\textsuperscript{\rm 1},
    Jiangtao Wen\textsuperscript{\rm 2}\thanks{Project Leader. \textsuperscript{\normalfont\textdagger}Corresponding author.}, Yuxing Han\textsuperscript{\rm 1}\textsuperscript{\normalfont\textdagger}
}
\affiliations{
    \textsuperscript{\rm 1}Tsinghua University\\
    \textsuperscript{\rm 2}NYU Shanghai\\
}

\begin{document}

\maketitle

\begin{abstract}
Layer pruning deletes a contiguous segment of decoder layers, shortening
every token's forward path but leaving the retained layers with inputs they
were never trained to consume. Existing boundary correctors---channel
alignment, per-token replacement---are pointwise: they repair token-local
mismatch but cannot, by construction, reproduce the cross-token response of
the removed self-attention sublayers. Reinserting attention would restore
that response at exactly the cost pruning seeks to remove. We introduce
\emph{FuseCorrect}: from a shared anchor produced by closed-form channel
alignment, a pointwise affine branch and a causal token-graph branch run in
parallel. The graph branch learns sparse local connectivity from feature
distances and unrolls graph-smoothness-inspired diffusion updates, giving
constrained cross-token refinement at a cost linear in sequence length.
Across five OPT and Llama backbones under seven-layer compression,
FuseCorrect trains only $0.21$--$0.53$M parameters---$20$--$49\times$ fewer
than fine-tuned LinearPatch (LP+FT)---yet attains the lowest six-corpus
aggregate perplexity (up to $24\%$ below LP+FT) and the highest mean
multiple-choice accuracy among evaluated compressed methods on every
backbone. Controlled ablations further show that its
learned connectivity contributes beyond added pointwise capacity and fixed
local topologies.

\end{abstract}

\section{Introduction}

\begin{figure}[t]
  \centering
  \includegraphics[width=\columnwidth]{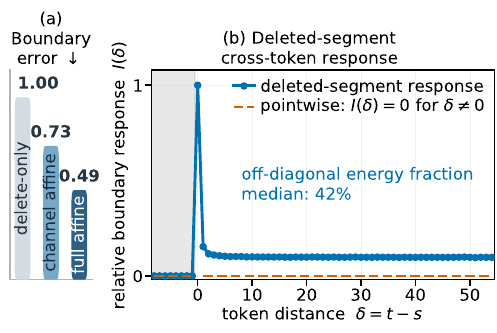}
  \caption{Pointwise correction reduces the boundary mismatch but cannot
  reproduce the cross-token response of a deleted segment. (a) The strongest
  tested pointwise map---a dense affine fit at each token---removes roughly half
  of the delete-only boundary error, while a substantial residual remains.
  (b) The deleted segment propagates a source-token perturbation to later
  positions, producing a causal off-position response that no pointwise map can
  express; the curve and shading show the median and interquartile range.}
  \label{fig:teaser}
\end{figure}

Every token generated by an autoregressive large language model (LLM) traverses the full decoder stack, so deleting entire layers shortens this fixed path without changing the model's external interface. Evidence that modern LLMs carry substantial depth redundancy \cite{PRUNE-06, PRUNE-12} has motivated a growing family of pruning, merging, and flattening strategies for selecting removable layers or segments \cite{PRUNE-01, PRUNE-04, PRUNE-14, PRUNE-18}. Much of this progress concerns which layers to remove, while recent analyses suggest that recovery after deletion can matter as much as the search itself \cite{REC-04}: deleting a contiguous segment removes a sequence of hidden-state refinement steps, leaving the retained layers with inputs they were never trained to consume. The central question is therefore not only which layers to remove, but what to restore---the representation the retained layers expect---and how to do so at low cost.

LinearPatch shows that training-free channel alignment at the pruning interface recovers much of the lost quality \cite{NEURIPS2025_e323ebf7}; follow-up schemes extend this compensation line \cite{DBLP:conf/aaai/ChenZZWWLLY26, yun2026ghosted}, and replacement methods such as LLM-Streamline train small per-token modules to imitate the removed layers \cite{REC-05, REP-11}. Despite their effectiveness, these correctors are predominantly pointwise: each output depends only on the input at the same position. They can therefore repair channel-level and activation-magnitude mismatch but cannot, by construction, introduce cross-token interaction. The deleted segment, by contrast, contains self-attention sublayers that mix information across tokens (Figure~\ref{fig:teaser}).

Reinserting attention would restore token mixing, but only by reintroducing the dense computation and parameters that pruning removes. What is needed instead is a lightweight cross-token operator whose update rule follows the gradient structure of an explicit objective rather than copying dense attention. Graph signal processing supplies such operators: a graph can be inferred from signal geometry under a smoothness prior, and algorithm unrolling turns the resulting iterative solver into a compact trainable module \cite{GSP-05, GSP-09}. Recent work unrolls such priors into transformer-like modules whose affinities come from feature distances rather than learned QKV projections \cite{GSP-12}. Although this literature does not address LLM compression, it offers a principled route to low-cost cross-token refinement without reinserting attention.

Building on this route, we introduce \emph{FuseCorrect}, a two-branch corrector inserted at the boundary of a deleted decoder-layer segment. A closed-form channel alignment first maps the boundary input to a shared anchor representation, on which both branches then operate in parallel. The affine branch handles token-local correction, adding a trainable low-rank residual that reshapes channel statistics at every position. The causal token-graph branch builds a sparse graph over a local causal window from learned feature distances and performs a small number of unrolled graph-diffusion steps, reinstating a constrained form of the cross-token refinement lost with the deleted segment. Together, they address token-local mismatch and missing cross-token refinement.

On five OPT and Llama backbones under seven-layer compression, with the segment-selection criterion and training budget fixed across trainable recovery methods, FuseCorrect trains only $0.21$--$0.53$M parameters---$20$--$49\times$ fewer than fine-tuned LinearPatch (LP+FT). It nonetheless attains the lowest six-corpus aggregate perplexity among evaluated compressed models on every backbone, up to $24\%$ below LP+FT, and ranks first on the downstream multiple-choice aggregate on all five backbones.

Our contributions are as follows:
\begin{itemize}
    \item We reframe depth pruning as layer-segment recovery, where a corrector must restore missing cross-token refinement, not only boundary statistics.
    \item We propose FuseCorrect, which pairs a pointwise affine branch with a causal token-graph branch over a shared closed-form alignment anchor.
    \item Controlled ablations show that learned cross-token connectivity contributes beyond added pointwise capacity and fixed local topologies.
\end{itemize}

\section{Related Work}

\paragraph{Depth Pruning and Layer Redundancy in LLMs.}
Depth pruning removes entire transformer blocks, motivated by evidence that many layers contribute only marginally \cite{PRUNE-06, PRUNE-12}. Prior work concentrates on which blocks to remove and how to restructure the depth path: importance-, task-, and gradient-based ranking \cite{PRUNE-01, PRUNE-03, PRUNE-08, ICLR2026_d2a82382}, automated or game-theoretic search \cite{PRUNE-14, ICLR2026_8105a80c}, and layer merging or flattening \cite{PRUNE-04, PRUNE-16, PRUNE-18}. Taking the selected segment as given, FuseCorrect focuses on lightweight recovery.

\paragraph{Post-Pruning Recovery and Compensation.}
For layer-pruned LLMs, LinearPatch traces much of the degradation to activation-magnitude mismatch at the pruning interface and repairs it with a training-free channel-scaling patch \cite{NEURIPS2025_e323ebf7}; later schemes extend this compensation line \cite{DBLP:conf/aaai/ChenZZWWLLY26, yun2026ghosted, REC-16, REC-17}. Replacement methods fit lightweight modules to the mapping of the removed layers \cite{REC-05, cunegatti-etal-2026-layers, REP-11}, while heavier recovery relies on continued pretraining or distillation \cite{PRUNE-05, REP-02}. The lightweight correctors are predominantly pointwise, projection-based, or boundary-local, and cannot by construction reproduce the cross-token mixing of the deleted self-attention sublayers. Relational distillation targets such structure but requires training a full student \cite{REP-08}; FuseCorrect instead adds constrained cross-token refinement to a lightweight corrector.

\paragraph{Graph Filtering and Algorithm Unrolling.}
Graph signal processing formalizes filtering on irregular domains and learns graphs from signal geometry under smoothness priors \cite{GSP-01, GSP-05, GSP-06}; algorithm unrolling turns iterative solvers of such objectives into compact trainable modules with explicit update semantics \cite{GSP-07, GSP-09}. Most directly related, unrolling learned graph-smoothness priors yields lightweight transformer-like modules whose attention-like affinities come from signal-dependent graph construction rather than learned QKV projections \cite{GSP-12, GSP-16, pmlr-v306-qi26j}. Although attention admits a graph reading \cite{ATTN-08}, our token-graph branch is not a full attention block: affinities come from learned metric distances within a sparse causal window, and the diffusion-inspired updates use no value projection.

\section{Method}

\begin{figure*}[t]
    \centering
    \includegraphics[width=\textwidth]{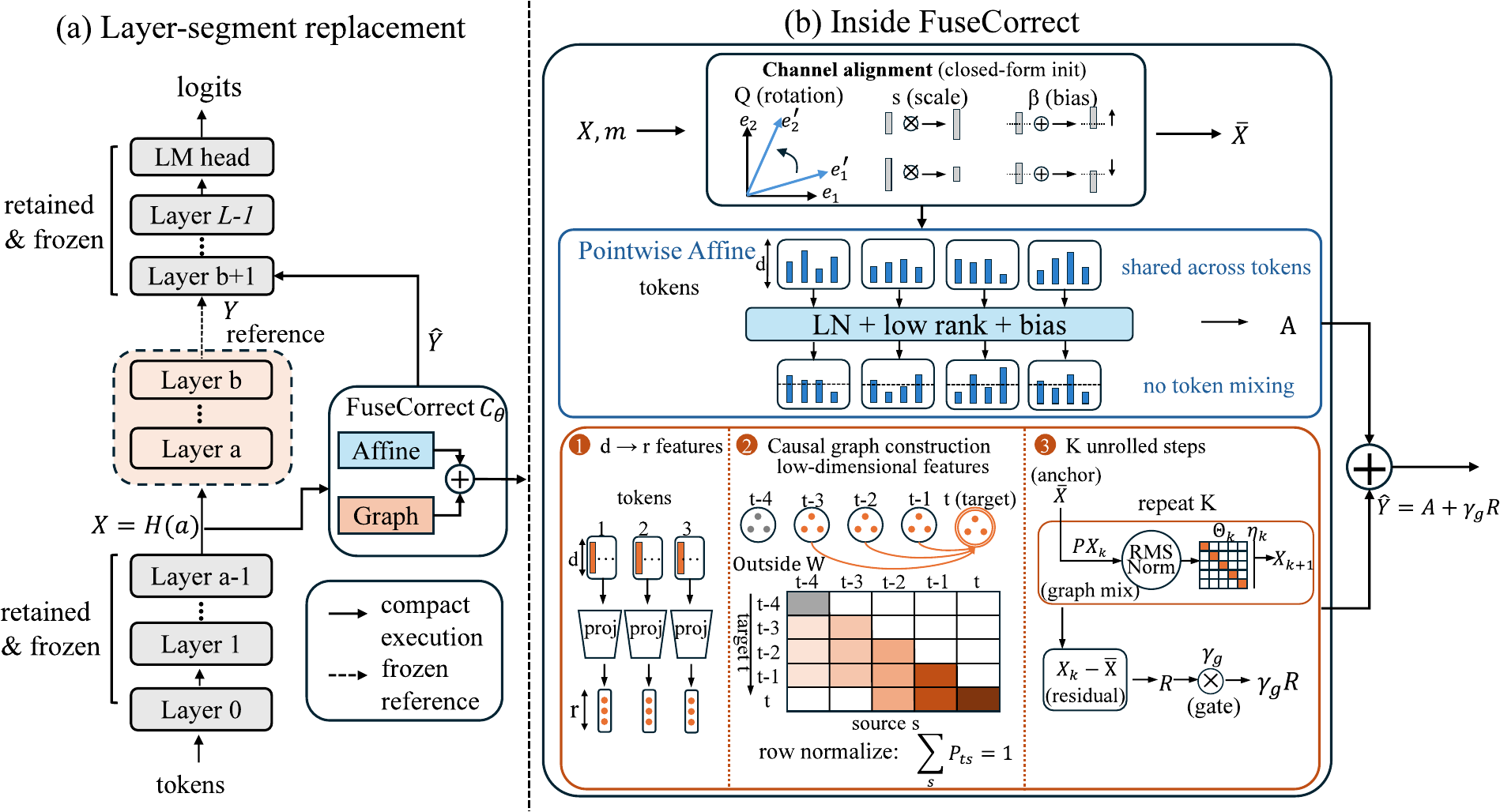}
    \caption{Overview of FuseCorrect. (a) Removed segment $G=[a,b]$: the full path supplies fitting targets, the compact path inserts the corrector between frozen prefix and suffix. (b) Closed-form alignment gives the shared anchor $\bar{X}$; the pointwise affine (blue) and causal token-graph (orange, row-normalized $P$ inset) branches run in parallel and are summed.}
    \label{fig:arch}
\end{figure*}

\subsection{Problem Setup: Recovery after Segment Deletion}

Let a pretrained decoder-only language model consist of $L$ transformer blocks $f_0,\dots,f_{L-1}$, and write $H^{(\ell)} \in \mathbb{R}^{T\times d}$ for the width-$d$ hidden states entering block $\ell$ on an input of length $T$, so that $H^{(\ell+1)} = f_\ell(H^{(\ell)})$. Layer pruning removes a contiguous segment $G=[a,b]$ of blocks, whose composition $\Phi_G = f_b \circ \cdots \circ f_a$, with $H^{(b+1)} = \Phi_G(H^{(a)})$, is the \emph{boundary map} that segment used to realize. Deletion replaces $\Phi_G$ by the identity, shifting the retained suffix away from its pretrained input distribution.

We cast recovery as learning a corrector $C_\theta$, inserted at the cut, such that $C_\theta(H^{(a)}; m) \approx \Phi_G(H^{(a)})$ on the input distribution, where $m \in \{0,1\}^{T}$ marks valid positions and all retained blocks stay frozen. We store $X = H^{(a)}$ and $Y = H^{(b+1)}$ row-wise, with $x_t,y_t\in\mathbb{R}^d$ as column vectors in per-token formulas. Segment selection is orthogonal; we follow prior recovery work \cite{NEURIPS2025_e323ebf7, REC-05}.

\subsection{The Structure of the Recovery Error}
\label{sec:recovery-error}

Existing recovery operators are \emph{pointwise}---one shared map $c$ applied at every position, $[C(X)]_t = c(x_t)$---and therefore satisfy $\partial [C(X)]_t / \partial x_s = 0$ for $s \neq t$. The boundary map violates exactly this: its $b-a+1$ self-attention sublayers make the output at position $t$ depend on all $s \le t$, so its Jacobian carries cross-position blocks that no pointwise corrector can realize, whatever its width or training budget.

This motivates two design objectives: token-local correction of the channel scale and offset drift between $H^{(a)}$ and $H^{(b+1)}$, which channel alignment partly repairs \cite{NEURIPS2025_e323ebf7}, and local causal cross-token refinement.

\subsection{FuseCorrect}

FuseCorrect meets both with two branches (Figure~\ref{fig:arch}). Both branches read a shared closed-form alignment anchor $\bar{X}$, so the graph branch derives its affinities from a representation no trainable residual has perturbed, and disabling that branch leaves a well-defined affine-only corrector.
\begin{equation}
C_\theta(X; m) = A(\bar{X}) + \lambda\, R(\bar{X}; m),
\label{eq:corrector}
\end{equation}
Here $A$ is the pointwise affine branch, $R$ the graph residual, and $\lambda$ a learned magnitude. Apart from the fixed rotation $Q$, every matrix and scalar below is an unconstrained trainable parameter, $\operatorname{LN}$ and $\operatorname{RMSNorm}$ are layer and RMS normalization, $\mathbf{1}$ is all-ones, and $\rho_a,\rho_g,r \ll d$.

\paragraph{Closed-form alignment.}
On calibration boundary pairs $(X, Y)$ from the full model we fit, without gradients,
\begin{equation}
\bar{x}_t = Q\,\mathrm{diag}(s)\,Q^{\top} x_t + \beta ,
\label{eq:lp}
\end{equation}
where $Q$ is a fixed orthogonal (block Walsh--Hadamard) rotation that spreads outlier channels before scaling, $s$ holds the per-channel least-squares scales from $Q^{\top}x_t$ to $Q^{\top}y_t$, and $\beta$ the mean of the remaining residual, yielding a channel-aligned initialization.

\paragraph{Affine branch.}
On top of $\bar{X}$, the affine branch learns a normalized low-rank residual,
\begin{equation}
A(\bar{X}) = \bar{X} + \operatorname{LN}(\bar{X})\, V_{a} U_{a}^{\top} + \mathbf{1}\,\beta_a^{\top},
\qquad V_{a}, U_{a} \in \mathbb{R}^{d\times \rho_a},
\label{eq:affine}
\end{equation}
The rank-$\rho_a$ term starts at zero ($U_{a}=0$) and the shared bias $\beta_a\in\mathbb{R}^{d}$ at the mean of $Y-\bar{X}$, so training begins at the closed-form anchor. The branch is deliberately pointwise, reshaping channel statistics at each position without moving information between positions.

\paragraph{Causal token-graph branch.}
To recover cross-token effects without reinstating attention, we induce cross-node structure from the geometry of the signal itself under a smoothness prior \cite{GSP-05, GSP-06}, embedding each aligned token and measuring similarity under a learned metric,
\begin{equation}
f_t = W_f^{\top} \operatorname{LN}(\bar{x}_t) \in \mathbb{R}^{r},
\;
w_{ts} = \exp\!\Big(\!-\tfrac{1}{2}\big\lVert L_m (f_t - f_s) \big\rVert_2^2\Big)
\label{eq:affinity}
\end{equation}
where $W_f\in\mathbb{R}^{d\times r}$ embeds tokens and $L_m\in\mathbb{R}^{r\times r}$ makes $M=L_m^{\top}L_m\succeq 0$ a learned Mahalanobis metric, with $L_m=I$ the plain Euclidean case. Eq.~\eqref{eq:affinity} applies when $m_t=m_s=1$ and $0 \le t-s \le W$ for a maximum backward lag $W$; otherwise $w_{ts}=0$. Row normalization $P_{ts}=w_{ts}/(\sum_{s'}w_{ts'}+\epsilon)$ with a small $\epsilon>0$ then yields a causal, windowed diffusion operator whose aggregation scale is neighbor-count invariant.

The update direction combines a tether to the anchor with a roughness measure over the causal neighborhood, and we unroll $K$ steps with learned step sizes and channel preconditioners \cite{GSP-07, GSP-09}:
\begin{align}
Z_k &= (X_k - \bar{X}) + \mu\,(X_k - P X_k), \label{eq:grad}\\
X_{k+1} &= X_k - \eta_k\, \Theta_k\!\big(\operatorname{RMSNorm}(Z_k)\big),
\quad X_0 = \bar{X}, \label{eq:unroll}
\end{align}
where $\mu>0$ and $\eta_k$ are learned scalars and $\Theta_k(Z) = Z\,\mathrm{diag}(\theta_k) + Z V_k U_k^{\top}$ with $\theta_k\in\mathbb{R}^d$, $V_k,U_k\in\mathbb{R}^{d\times\rho_g}$. For symmetric $P$, $Z_k$ is exactly the gradient of $\tfrac{1}{2}\lVert X-\bar{X}\rVert_F^2 + \tfrac{\mu}{2}\operatorname{tr}\big(X^{\top}(I-P)X\big)$; our causal $P$ is generally asymmetric, so we keep the update structure but regard the iteration as diffusion-inspired rather than an exact minimizer.

The branch returns $R(\bar{X}; m) = \operatorname{RMSNorm}(X_K - \bar{X})$, scaled in Eq.~\eqref{eq:corrector} by $\lambda = \gamma\, g$ with trainable $\gamma$ and a scalar sigmoid gate $g\in(0,1)$ initialized near zero, so the graph pathway starts near zero and grows only as training warrants. Affinities live in an $r$-dimensional space, $P$ acts on the current states with no value projection, and $\Theta_k$ applies only a diagonal-plus-low-rank channel map. Because the graph is built once and each token draws from at most $W+1$ sources, a banded implementation costs $O(TWr)$ to build the graph and $O(TWd)$ per step, linear in $T$.

\subsection{Training}

We first fit $s$ and $\beta$ in Eq.~\eqref{eq:lp} in closed form on boundary pairs from 64 WikiText calibration examples, then train in two gradient stages on 3,000 WikiText examples with no downstream-task labels. A local stage regresses the corrector onto the boundary map over cached pairs,
\begin{equation}
\mathcal{L}_{\mathrm{local}}
= \frac{\sum_{t} m_t \,\big\lVert [C_\theta(X;m)]_t - y_t \big\rVert_2^2}{d\sum_{t} m_t},
\label{eq:local}
\end{equation}
where $m_t$ masks padding and the loss is averaged over sequences; it needs no backbone forward pass and supervises both branches densely toward $\Phi_G$. Because residual interface error compounds as it propagates through the frozen retained suffix, a global stage then inserts the corrector into the compact model and distills the teacher's predictive distribution, minimizing $\mathrm{KL}\big(p_{\mathrm{full}}(\cdot \mid u_{\le t}) \,\|\, p_{\theta}(\cdot \mid u_{\le t})\big)$ over valid positions $t$, where $u_{\le t}$ is the raw-token prefix. The teacher-dependent KL is costlier than cached local regression, so we use 3,000 local updates followed by 1,000 KL updates. Appendix~\ref{app:hyperparameters} gives complete settings.

\section{Experiments}

\subsection{Experimental Setup}

\paragraph{Models and compression protocol.}
We evaluate FuseCorrect on OPT-1.3B, OPT-6.7B, and OPT-13B~\citep{zhang2022optopenpretrainedtransformer}, Llama-2-7B~\citep{touvron2023llama}, Llama-3.1-8B~\citep{dubey2024llama}, and the Qwen3 series~\citep{yang2025qwen3}. For recovery-based methods, we use the task-agnostic cosine-similarity criterion adopted by LinearPatch and LLM-Streamline to select one contiguous segment~\citep{NEURIPS2025_e323ebf7,REC-05}; ShortGPT follows its original layer-importance rule~\citep{PRUNE-01}.

\paragraph{Baselines.}
Our baselines span delete-only pruning with ShortGPT~\citep{PRUNE-01} and SLEB~\citep{PRUNE-03}, training-free alignment with LinearPatch (LP)~\citep{NEURIPS2025_e323ebf7}, its fine-tuned variant LP+FT, and LLM-Streamline~\citep{REC-05}, using its official width-$4d$ MLP setting (SL$_{\mathrm{MLP}}$-LM) and a parameter-matched lightweight pointwise variant (SL$_{\mathrm{MLP}}$-PM). We also compare with GRASP~\citep{REP-11}, which uses calibration gradients to select the singular components retained in each compressed weight matrix. All trainable baselines use fine-tuning configurations identical to FuseCorrect: the same dataset, sample count, and training steps. By default, each model--method pair uses two fixed seeds.

\paragraph{Datasets and metrics.}
We measure language-modeling quality on WikiText-2, C4, PTB, Paloma, Pile-10K, and LAMBADA16. WikiText-2 evaluates recovery near the calibration distribution, C4 and PTB test cross-corpus transfer, and the remaining benchmarks broaden coverage across domains, discourse completion, and multilingual variation. Downstream capability is evaluated zero-shot on ARC, HellaSwag, PIQA, BoolQ, COPA, RACE, WinoGrande, WSC, CommonsenseQA, MMLU subjects, OpenBookQA, SciQ, TruthfulQA-MC2, and SocialIQA. See Appendix~\ref{app:datasets-metrics} for dataset composition and aggregation rules.

\subsection{Main Results}

\begin{table*}[t]
\centering
\small
\setlength{\tabcolsep}{0.75pt}
\begin{tabular}{@{}llr*{11}{>{\centering\arraybackslash}p{1.02cm}}@{\hspace{0.55em}}>{\centering\arraybackslash}p{1.05cm}@{}}
\toprule
 & & & \multicolumn{11}{c}{\textbf{Downstream} $\uparrow$} & \multicolumn{1}{c}{\textbf{LM} $\downarrow$} \\
\cmidrule(lr){4-14}\cmidrule(l){15-15}
\textbf{Model} & \textbf{Method} & \textbf{Par.} & \textbf{ARC-C} & \textbf{ARC-E} & \textbf{HS} & \textbf{PIQA} & \textbf{BoolQ} & \textbf{COPA} & \textbf{RACE} & \textbf{WG} & \textbf{WSC} & \textbf{Avg.} & \textbf{RP} & \textbf{PPL6} \\
\midrule
         & Dense                        &    -- & 28.0 & 51.0 & 53.6 & 71.1 & 57.1 & 78.0 & 34.9 & 58.5 & 73.3 & 56.2 & 100.0 & 32.8 \\
\cmidrule(lr){2-14}\cmidrule(l){15-15}
         & ShortGPT                     &    -- & 22.3 & 31.3 & 27.3 & 55.6 & 44.1 & 55.0 & 22.4 & 49.3 & 52.7 & 40.0 &  71.2 & / \\
         & LP                           &    -- & 21.2 & 34.7 & 28.9 & 56.0 & 59.3 & 60.0 & 23.8 & 50.7 & 52.4 & 43.0 &  76.5 & 5648.9 \\
         & LP+FT                        &  4.19 & 24.9 & 45.9 & 42.8 & 65.3 & 56.9 & 74.0 & 30.2 & 54.5 & 63.7 & 50.9 &  90.6 & 162.4 \\
         & SL$_{\mathrm{MLP}}$-PM      &  0.21 & 24.5 & 27.0 & 26.3 & 50.2 & 38.1 & 51.0 & 23.9 & 48.5 & 51.6 & 37.9 &  67.4 & / \\
         & SL$_{\mathrm{MLP}}$-LM      & 33.56 & 25.3 & 39.3 & 38.8 & 59.8 & 55.2 & 74.0 & 28.8 & 53.0 & 52.7 & 47.4 &  84.3 & 370.2 \\
\cmidrule(lr){2-15}
\multirow{-7}{*}{\rotatebox[origin=c]{90}{OPT-1.3B}}
         & \textbf{FuseCorrect}         &  0.21 & 24.2 & 46.2 & 45.2 & 66.0 & 59.3 & 79.0 & 30.4 & 55.2 & 61.5 & \textbf{51.9} & \textbf{92.3} & \textbf{126.5} \\
\midrule
         & Dense                        &     -- & 34.4 & 60.3 & 67.2 & 76.7 & 67.1 & 79.0 & 38.9 & 65.1 & 82.4 & 63.5 & 100.0 & 22.2 \\
\cmidrule(lr){2-14}\cmidrule(l){15-15}
         & ShortGPT                     &     -- & 22.4 & 29.8 & 27.9 & 52.2 & 40.6 & 61.0 & 23.3 & 52.8 & 48.0 & 39.8 &  62.7 & / \\
         & LP                           &     -- & 23.2 & 31.0 & 28.6 & 53.4 & 38.0 & 54.0 & 22.7 & 50.6 & 50.5 & 39.1 &  61.6 & / \\
         & LP+FT                        &  16.78 & 31.9 & 55.6 & 60.1 & 72.3 & 58.1 & 73.0 & 34.3 & 59.7 & 72.5 & 57.5 &  90.6 & 56.5 \\
         & SL$_{\mathrm{MLP}}$-PM      &   0.42 & 24.1 & 25.2 & 25.7 & 49.3 & 37.9 & 52.0 & 21.5 & 49.3 & 50.2 & 37.3 &  58.7 & / \\
         & SL$_{\mathrm{MLP}}$-LM      & 134.24 & 27.2 & 47.2 & 50.3 & 64.2 & 52.2 & 70.0 & 33.5 & 56.0 & 61.9 & 51.4 &  80.9 & 157.9 \\
\cmidrule(lr){2-15}
\multirow{-7}{*}{\rotatebox[origin=c]{90}{OPT-6.7B}}
         & \textbf{FuseCorrect}         &   0.43 & 31.8 & 58.2 & 63.9 & 75.1 & 63.0 & 76.0 & 36.0 & 60.4 & 74.4 & \textbf{59.9} & \textbf{94.3} & \textbf{42.9} \\
\midrule
         & Dense                        &     -- & 34.8 & 61.3 & 69.9 & 76.6 & 66.0 & 83.0 & 38.0 & 67.1 & 82.8 & 64.4 & 100.0 & 20.1 \\
\cmidrule(lr){2-14}\cmidrule(l){15-15}
         & ShortGPT                     &     -- & 22.8 & 33.7 & 27.9 & 57.2 & 43.6 & 61.0 & 22.3 & 51.1 & 50.2 & 41.1 &  63.8 & / \\
         & LP                           &     -- & 24.7 & 28.8 & 28.3 & 52.7 & 38.5 & 54.0 & 21.5 & 51.9 & 51.3 & 39.1 &  60.7 & / \\
         & LP+FT                        &  26.21 & 26.5 & 46.9 & 68.2 & 64.0 & 60.2 & 80.0 & 36.5 & 63.3 & 77.3 & 58.1 &  90.2 & 32.6 \\
         & SL$_{\mathrm{MLP}}$-PM      &   0.53 & 25.0 & 26.1 & 26.5 & 50.1 & 38.8 & 50.0 & 22.0 & 51.0 & 51.6 & 37.9 &  58.9 & / \\
         & SL$_{\mathrm{MLP}}$-LM      & 209.74 & 28.3 & 47.9 & 49.5 & 65.3 & 55.3 & 70.0 & 32.8 & 55.5 & 61.9 & 51.9 &  80.6 & 157.1 \\
\cmidrule(lr){2-15}
\multirow{-7}{*}{\rotatebox[origin=c]{90}{OPT-13B}}
         & \textbf{FuseCorrect}         &   0.53 & 27.6 & 52.4 & 67.9 & 67.9 & 62.2 & 82.0 & 37.2 & 64.3 & 76.9 & \textbf{59.8} & \textbf{92.9} & \textbf{28.6} \\
\bottomrule
\end{tabular}
\caption{Downstream accuracy and language-modeling perplexity for OPT backbones. Par. denotes trainable parameters added to the frozen backbone, in millions; a dash denotes none. HS and WG are HellaSwag and WinoGrande. The visually separated PPL6 column reports geometric-mean perplexity over WikiText-2, C4, PTB, Paloma, Pile-10K, and LAMBADA16. A slash marks metric explosion (PPL $>10{,}000$). Bold indicates the best compressed-model Avg., RP, and PPL6.}
\label{tab:opt-mcq-standard}
\end{table*}

\begin{table*}[t]
\centering
\small
\setlength{\tabcolsep}{1.4pt}
\begin{tabular}{@{}llr*{9}{>{\centering\arraybackslash}p{1.06cm}}@{\hspace{0.75em}}>{\centering\arraybackslash}p{1.28cm}@{}}
\toprule
 & & & \multicolumn{9}{c}{\textbf{Language Modeling} $\downarrow$} & \multicolumn{1}{c}{\textbf{Downstream} $\uparrow$} \\
\cmidrule(lr){4-12}\cmidrule(l){13-13}
\textbf{Model} & \textbf{Method} & \textbf{Params} & \textbf{WT2} & \textbf{C4} & \textbf{PTB} & \textbf{PPL3} & \textbf{Paloma} & \textbf{Pile} & \textbf{LAMB.} & \textbf{Geo.} & \textbf{Avg.} & \textbf{MCQ19} \\
\midrule
         & Dense                        &     -- &  5.5 &   7.0 &   22.5 & 11.7 &   28.6 &   22.6 &  18.2 &  14.7 &  17.4 & 61.0 \\
\cmidrule(lr){2-12}\cmidrule(l){13-13}
         & ShortGPT                     &     -- & 18.5 &  21.0 &   57.5 & 32.3 &  173.1 &  147.6 & 516.9 &  81.6 & 155.8 & 47.7 \\
         & LP                           &     -- & 13.2 &  14.6 &   46.0 & 24.6 &   93.9 &   81.6 & 165.2 &  47.3 &  69.1 & 48.4 \\
         & LP+FT                        &  16.78 &  9.2 &  11.9 & \textbf{35.4} & \textbf{18.8} &   67.5 & \textbf{57.8} & 112.9 &  34.6 &  49.1 & 50.5 \\
         & SL$_{\mathrm{MLP}}$-PM      &   0.42 & 303.0 & 1047.8 & 1336.9 & 895.9 & / & / & / & / & / & 33.1 \\
         & SL$_{\mathrm{MLP}}$-LM      & 134.24 &  8.8 &  47.7 &   94.6 & 50.4 & 1706.2 & 2436.9 & 993.4 & 234.0 & 881.3 & 48.8 \\
\cmidrule(lr){2-13}
\multirow{-7}{*}{\rotatebox[origin=c]{90}{Llama-2-7B}}
         & \textbf{FuseCorrect}         &   0.43 & \textbf{8.6} & \textbf{11.8} & 36.4 & 18.9 & \textbf{67.0} & 59.1 & \textbf{106.7} & \textbf{34.1} & \textbf{48.3} & \textbf{50.6} \\
\midrule
         & Dense                        &     -- &  6.2 &   9.0 &   10.6 &  8.6 &   21.3 &   17.1 &  15.4 &  12.2 &  13.3 & 72.0 \\
\cmidrule(lr){2-12}\cmidrule(l){13-13}
         & ShortGPT                     &     -- & 63.5 &  55.1 &   68.6 & 62.4 &  340.4 &  354.4 & / & 313.3 & 5594.9 & 60.6 \\
         & LP                           &     -- & 49.9 &  63.8 &   64.2 & 59.3 &  459.2 &  582.0 & / & 345.5 & 5392.7 & 54.7 \\
         & LP+FT                        &  16.78 & 13.9 &  19.7 &   27.3 & 20.3 &   71.8 &   63.3 & 217.7 &  44.1 &  68.9 & 67.1 \\
         & SL$_{\mathrm{MLP}}$-PM      &   0.42 & 1352.0 & 8666.8 & / & 9001.5 & / & / & / & / & / & 33.1 \\
         & SL$_{\mathrm{MLP}}$-LM      & 134.24 & 12.2 & 109.3 &  114.8 & 78.8 & 2989.1 & 5228.6 & 2480.1 & 425.4 & 1822.3 & 62.4 \\
\cmidrule(lr){2-13}
\multirow{-7}{*}{\rotatebox[origin=c]{90}{Llama-3.1-8B}}
         & \textbf{FuseCorrect}         &   0.43 & \textbf{10.9} & \textbf{17.4} & \textbf{21.5} & \textbf{16.6} & \textbf{61.0} & \textbf{58.5} & \textbf{142.9} & \textbf{35.7} & \textbf{52.0} & \textbf{67.6} \\
\bottomrule
\end{tabular}
\caption{Language-modeling perplexity and downstream performance for Llama backbones. Params denotes trainable parameters added to the frozen backbone, in millions; a dash denotes none. Paloma and LAMB. report geometric means over their subsets or variants. PPL3 is the arithmetic mean over WT2, C4, and PTB; Geo.\ and Avg.\ are the geometric and arithmetic means over all six surfaces. The visually separated MCQ19 column reports the mean score (\%) over 19 downstream tasks. A slash marks metric explosion (PPL $>10{,}000$).}
\label{tab:llama-ppl}
\end{table*}

\paragraph{Consistent gains at a fraction of the trainable cost.}
Tables~\ref{tab:opt-mcq-standard} and~\ref{tab:llama-ppl} show one pattern across backbones: FuseCorrect attains both the lowest six-surface geometric-mean perplexity (PPL6) and the highest downstream aggregate among compressed models on all five, while training only $0.21$--$0.53$M parameters, $20$--$49\times$ fewer than LP+FT. On the three OPT backbones it lowers PPL6 by $12$--$24\%$ relative to LP+FT, raises the nine-task average by $1.0$--$2.4$ points, and retains $92.3$--$94.3\%$ of the Dense average against at most $90.6\%$ for any baseline. On Llama-3.1-8B, FuseCorrect is the best compressed model on all six language-modeling surfaces, cutting their geometric mean from LP+FT's $44.1$ to $35.7$ ($-19\%$) while also leading MCQ19 ($67.6$ versus $67.1$). Recovery quality and trainable cost therefore improve together rather than trading off.

\begin{table}[t]
    \centering
    \small
    \setlength{\tabcolsep}{3pt}
    \begin{tabular}{@{}lrrrr@{}}
        \toprule
        & \multicolumn{2}{c}{Gemma-4-E4B} & \multicolumn{2}{c}{Qwen3.5-4B-Base} \\
        \cmidrule(lr){2-3}\cmidrule(l){4-5}
        Method & Geo-PPL$_3$ $\downarrow$ & MCQ9 $\uparrow$ & Geo-PPL$_3$ $\downarrow$ & MCQ9 $\uparrow$ \\
        \midrule
        Dense                    & 52.22 & 74.83 & 10.98 & 72.15 \\
        \midrule
        LP+FT                    & 100.69 & 68.24 & 13.94 & 62.59 \\
        SL$_{\mathrm{MLP}}$-PM   & 6739.04 & 38.76 & 420.61 & 40.31 \\
        SL$_{\mathrm{MLP}}$-LM   & 102.00 & 57.26 & 19.94 & 58.68 \\
        GRASP (rank 1)           & 72.59 & 64.96 & 14.23 & 60.76 \\
        FuseCorrect              & \textbf{67.47} & \textbf{68.39} & \textbf{12.99} & \textbf{63.71} \\
        \bottomrule
    \end{tabular}
    \caption{Recovery on Gemma and Qwen. Geo-PPL$_3$ is the geometric mean of WikiText-2, C4, and PTB perplexities. MCQ9 is mean accuracy (\%) on nine zero-shot tasks. Bold marks the best compressed result in each column.}
    \label{tab:gemma-qwen-recovery}
\end{table}

\paragraph{Recovery on Gemma and Qwen.}
FuseCorrect also achieves the lowest Geo-PPL$_3$ and highest MCQ9 accuracy among the compressed models on Gemma-4-E4B and Qwen3.5-4B-Base (Table~\ref{tab:gemma-qwen-recovery}). Relative to GRASP, it lowers Geo-PPL$_3$ from 72.59 to 67.47 on Gemma and from 14.23 to 12.99 on Qwen, with corresponding MCQ9 gains of 3.43 and 2.95 percentage points. LP+FT comes closest on MCQ9, trailing FuseCorrect by 0.15 points on Gemma and 1.12 on Qwen.

\paragraph{Pointwise capacity does not substitute for cross-token correction.}
Both LLM-Streamline variants are pointwise. At FuseCorrect's budget, SL$_{\mathrm{MLP}}$-PM exceeds a PPL6 of $10{,}000$ on all three OPT backbones and on several Llama surfaces; SL$_{\mathrm{MLP}}$-LM uses $34$--$210$M trainable parameters and still trails FuseCorrect on every aggregate. The next subsection compares function classes within one architecture at a fixed budget. Appendix~\ref{app:detailed-results} reports per-surface and per-task breakdowns and comparisons with Ghosted Layers and PRUNE \& COMP (Appendix~\ref{app:recent-baselines}); Appendix~\ref{app:robustness} covers other removal depths.

\begin{figure}[tb]
    \centering
    \includegraphics[width=0.96\columnwidth]{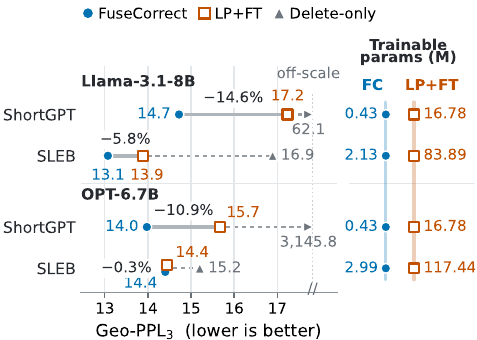}
    \caption{Selector-conditioned recovery. Rows report Geo-PPL$_3$ for matched delete-only and two correctors; right rails give total trainable parameters (M). Arrows denote off-scale delete-only values. Lower is better.}
    \label{fig:selector-conditioned-recovery}
\end{figure}

\paragraph{Selector-conditioned recovery.}
Following LinearPatch's plug-and-play protocol, we freeze the seven-layer sets chosen by ShortGPT and SLEB on Llama-3.1-8B and OPT-6.7B and attach both correctors to the same set, instantiating one corrector per maximal contiguous segment and reporting totals across segments. Figure~\ref{fig:selector-conditioned-recovery} shows that both correctors improve over matched delete-only in all four cells, and that FuseCorrect reaches lower Geo-PPL$_3$ than LP+FT in every cell ($0.3$--$14.6\%$) with $0.43$--$2.99$M rather than $16.78$--$117.44$M trainable parameters. FuseCorrect's advantage is therefore not tied to a single selector.

\begin{table*}[!t]
    \centering
    \small
    \setlength{\tabcolsep}{3.5pt}
    \renewcommand{\arraystretch}{1.12}
    \begin{tabular*}{\textwidth}{@{\extracolsep{\fill}}llrrrr@{\hspace{1.4em}}rrrr@{}}
        \toprule
        & & \multicolumn{4}{c}{\textbf{Quantize after recovery}}
            & \multicolumn{4}{c}{\textbf{Recover after quantization}} \\
        \cmidrule(lr){3-6}\cmidrule(l){7-10}
        & & \multicolumn{2}{c}{Dense reference} & \multicolumn{2}{c}{\textbf{FuseCorrect}}
            & \multicolumn{2}{c}{Delete-only} & \multicolumn{2}{c}{\textbf{FuseCorrect}} \\
        \cmidrule(lr){3-4}\cmidrule(lr){5-6}\cmidrule(lr){7-8}\cmidrule(l){9-10}
        Backbone & Precision & Geo-PPL$_3$ $\downarrow$ & MCQ9 $\uparrow$ & Geo-PPL$_3$ $\downarrow$ & MCQ9 $\uparrow$
                             & Geo-PPL$_3$ $\downarrow$ & MCQ9 $\uparrow$ & Geo-PPL$_3$ $\downarrow$ & MCQ9 $\uparrow$ \\
        \midrule
        \multirow{3}{*}{OPT-6.7B}
            & BF16             & 11.863 & 63.38 & 13.998 & 59.81 & \multicolumn{4}{c}{---} \\
            & AWQ W4A16        & 12.018 & 62.81 & 14.367 & 59.12 & 3480.241 & 39.209 & 14.289 & 59.299 \\
            & SmoothQuant W8A8 & 11.881 & 63.32 & 14.035 & 59.56 & 3146.141 & 38.790 & 13.979 & 60.326 \\
        \midrule
        \multirow{3}{*}{Llama-3.1-8B}
            & BF16             & 8.395 & 74.41 & 15.953 & 66.70 & \multicolumn{4}{c}{---} \\
            & AWQ W4A16        & 8.886 & 73.21 & 16.602 & 65.72 & 2110.766 & 46.234 & 16.500 & 65.687 \\
            & SmoothQuant W8A8 & 8.522 & 74.24 & 16.137 & 66.19 & 1973.404 & 47.269 & 16.235 & 65.653 \\
        \bottomrule
    \end{tabular*}
    \caption{FuseCorrect with AWQ~\citep{FND-07} and SmoothQuant~\citep{FND-06}. BF16 rows give the unquantized references. In the left panel, the FP32 corrector stays fixed during backbone quantization. In the right panel, we remove the same seven layers from the quantized backbone and train a new FP32 corrector with the retained weights frozen. MCQ9 is mean accuracy (\%).}
    \label{tab:quantization-recovery}
\end{table*}

\paragraph{Depth compression complements quantization.}
Quantization lowers the precision of decoder projections while leaving the number of sequential layers per token unchanged. FuseCorrect shortens this path from 32 to 25 backbone layers on OPT-6.7B and Llama-3.1-8B, and the accuracy gains from layer recovery persist under both AWQ and SmoothQuant (Table~\ref{tab:quantization-recovery}). Quantizing the recovered model lowers MCQ9 by less than one percentage point relative to its BF16 reference. When quantization comes first, fitting only the 0.427M-parameter corrector after layer removal restores 18.384--21.536 MCQ9 percentage points over matched deletion alone. A recovered checkpoint can thus be quantized without refitting its corrector, and an existing low-bit checkpoint can be shortened without recalibrating its backbone.

\paragraph{Deployment latency.}
On Llama-3.1-8B at $T=2048$ under the seven-layer setting, time-to-first-token is $197$\,ms (Dense), $151$\,ms (delete-only), $161$\,ms (LP+FT), and $160$\,ms (FuseCorrect): both correctors retain about $80\%$ of the delete-only speedup at indistinguishable cost, so FuseCorrect matches LP+FT's deployment latency on far fewer trained parameters. Its unfused banded graph operator leaves headroom that a dedicated kernel could recover. Across three OPT-6.7B workloads, the FuseCorrect architecture reduces end-to-end request latency by 17.3--18.3\% relative to Dense (Appendix~\ref{sec:app-generation-efficiency}).

\subsection{Is Cross-Token Mixing Necessary?}
\label{sec:cross-token-necessary}

\begin{figure*}[t]
    \centering
    \includegraphics[width=\textwidth]{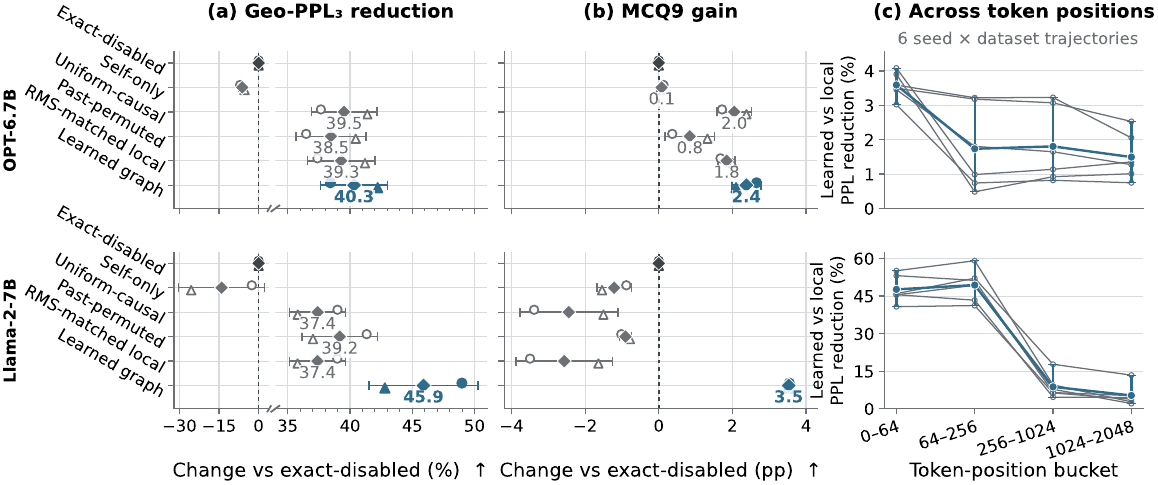}
    \caption{Controlled analysis of the learned token connectivity in FuseCorrect. (a) Geo-PPL$_3$ reduction and (b) MCQ9 gain are measured relative to the same checkpoint with graph contribution disabled; MCQ9 averages the nine tasks reported in Table~\ref{tab:opt-mcq-standard}. (c) Learned connectivity is compared with the contribution-RMS-matched local control across token-position buckets.}
    \label{fig:learned-graph-controls-and-scope}
\end{figure*}

Our analysis argued structurally that no pointwise corrector can reproduce the boundary map's cross-position response; we now test this empirically. The question is function class, not capacity: with the parameter budget fixed, we vary only whether the operator can move information between positions, through exact removal, an affine control, connectivity replacements, and an attention mixer. Geo-PPL$_3$ is geometric-mean perplexity over WikiText-2, C4, and PTB; MCQ9 is the nine-task mean of Table~\ref{tab:opt-mcq-standard}. Figure~\ref{fig:learned-graph-controls-and-scope} reports paired two-seed effects as mean~$\pm$~s.d.

\paragraph{Pointwise capacity is not the bottleneck.}
In Table~\ref{tab:parameter-matched-affine}, Affine-PM raises the pointwise affine rank from 16 to 50 on both backbones, with FuseCorrect fixed at 427K trainable parameters. This closes $57.13\pm3.73\%$ of the Affine-to-FuseCorrect log-perplexity gap on OPT-6.7B but on Llama-2-7B raises Geo-PPL$_3$ by $3.0\%$ over the narrower branch; FuseCorrect leads PM on both metrics and both backbones. Disabling the graph branch at inference, by zeroing its contribution in the trained checkpoint, shows that it is used: against this control FuseCorrect reduces Geo-PPL$_3$ by $40.33\pm2.69\%$ and raises MCQ9 by $2.38\pm0.39$ points on OPT-6.7B; on Llama-2-7B, $45.90\pm4.37\%$ and $3.53\pm0.02$ points; both seeds improve on both metrics.

\begin{table}[t]
    \centering
    \small
    \setlength{\tabcolsep}{5pt}
    \begin{tabular*}{\columnwidth}{@{\extracolsep{\fill}}lrrrrrrr@{}}
        \toprule
         & \multicolumn{3}{c}{Geo-PPL$_3$ $\downarrow$} & \multicolumn{3}{c}{MCQ9 $\uparrow$} \\
        \cmidrule(lr){2-4}\cmidrule(l){5-7}
        Model & PM & LA & FC & PM & LA & FC \\
        \midrule
        OPT-6.7B & 15.11 & 15.55 & \textbf{14.00} & 58.4 & 57.2 & \textbf{59.9} \\
        Llama-2-7B & 15.68 & 16.95 & \textbf{15.46} & 62.5 & 63.1 & \textbf{63.4} \\
        \bottomrule
    \end{tabular*}
    \caption{Parameter-matched controls at FuseCorrect's budget. PM widens only the pointwise affine branch; LA replaces the token-graph branch with single-head causal local attention over the same window; FC is full FuseCorrect. PM and LA train 430K parameters against FC's 427K; the original affine branch trains 152K.}
    \label{tab:parameter-matched-affine}
\end{table}

\paragraph{Connectivity at matched correction scale.}
Figure~\ref{fig:learned-graph-controls-and-scope}(a--b) varies only the token-to-token connectivity of FuseCorrect's graph branch under an otherwise identical protocol. \emph{Self-only} retains diagonal messages; \emph{uniform-causal} averages a 128-token causal window; \emph{past-permuted} preserves row mass and neighbor count while permuting source tokens; and \emph{RMS-matched local} uses a frozen causal distance kernel fitted on a separate matching set. RMS-matched local additionally equalizes correction magnitude: for each evaluated example we rescale its graph contribution by the learned-to-local contribution-RMS ratio, matching FuseCorrect's contribution RMS to within $2.41\times10^{-8}$ relative error and thereby isolating connectivity at matched correction magnitude; the other replacements control topology.

The controls separate what they remove. Self-only reduces the graph branch to a diagonal pointwise operator and fails on both backbones. Fixed cross-token topologies fare better but unevenly: on OPT-6.7B they recover perplexity but trail FuseCorrect on MCQ9; on Llama-2-7B they lower Geo-PPL$_3$ but also MCQ9, whereas FuseCorrect reduces Geo-PPL$_3$ by $45.90\%$ and gains $3.53$ MCQ9 points. Against RMS-matched local, the tightest control, FuseCorrect's learned routing improves Geo-PPL$_3$/MCQ9 by $1.70\pm0.05\%$/$0.54\pm0.63$ points on OPT-6.7B and $13.67\pm3.87\%$/$6.10\pm1.34$ points on Llama-2-7B.

These controls vary only the operator's connectivity; local attention (LA) instead replaces the operator with single-head causal attention over the same window at a matched budget, testing whether a generic learned token mixer suffices. LA yields $11.1\%$ and $9.6\%$ higher Geo-PPL$_3$ and lower MCQ9 than FuseCorrect on both backbones, and on OPT-6.7B it also trails PM on both metrics. With the self-only and PM controls, these results indicate that cross-token interaction is needed but not sufficient; FuseCorrect's gains stem from how its graph operator constructs that interaction.

\paragraph{Position-wise structural gains.}
Figure~\ref{fig:learned-graph-controls-and-scope}(c) breaks the learned-versus-RMS-matched-local comparison down by position, and every bucket favors FuseCorrect. OPT-6.7B gains $3.59\%$ at tokens 0--64 and $1.49$--$1.80\%$ later; Llama-2-7B gains $5.31$--$49.41\%$. All six seed--dataset trajectories are positive, so the advantage persists throughout the sequence and is largest with limited causal history.

\begin{figure}[tb]
    \centering
    \includegraphics[width=\columnwidth]{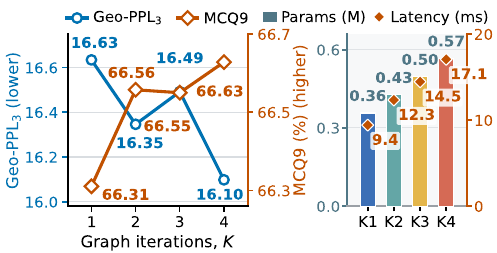}
    \caption{Quality--cost effect of graph-unrolling depth. The left panel reports Geo-PPL$_3$ (lower is better) and MCQ9 accuracy (higher is better) for $K=1$--$4$. The right panel uses bar height for trainable parameters and orange diamonds for $T=2048$ corrector-only latency.}
    \label{fig:k-iteration-ablation}
\end{figure}

\begin{table}[tb]
    \centering
    \small
    \setlength{\tabcolsep}{3.5pt}
    \begin{tabular}{@{}l*{4}{rr}@{}}
        \toprule
        & \multicolumn{2}{c}{$32$}
        & \multicolumn{2}{c}{$64$}
        & \multicolumn{2}{c}{$128$}
        & \multicolumn{2}{c}{$256$} \\
        \cmidrule(lr){2-3}\cmidrule(lr){4-5}\cmidrule(lr){6-7}\cmidrule(lr){8-9}
        Model & P & M & P & M & P & M & P & M \\
        \midrule
        OPT   & 14.2 & \textbf{60.4} & 14.1 & 59.9 & \textbf{14.0} & 59.9 & 14.3 & 59.9 \\
        L3.1  & 16.4 & 66.6 & 16.4 & 66.6 & \textbf{16.0} & \textbf{66.7} & 16.3 & 66.4 \\
        \bottomrule
    \end{tabular}
    \caption{Causal-window ablation, grouped by $W$. P is Geo-PPL$_3$ ($\downarrow$), and M is MCQ9 accuracy ($\uparrow$). OPT denotes OPT-6.7B, and L3.1 denotes Llama-3.1-8B.}
    \label{tab:causal-window-ablation}
\end{table}

\subsection{Ablations on Graph Iterations and Causal Window}

\paragraph{Graph iterations.} We vary $K\in\{1,2,3,4\}$ on Llama-3.1-8B with a fixed deleted segment and $W=128$; each $K<4$ model initializes its $K$ update blocks from the first $K$ blocks of a common $K=4$ model, so all four points share initialization and the $K=2$ point is not the main-text checkpoint. Figure~\ref{fig:k-iteration-ablation} shows a quality--cost trade-off: MCQ9 rises from $66.31$ at $K=1$ to $66.63$ at $K=4$ and Geo-PPL$_3$ falls to its minimum of $16.10$, both with a slight reversal at $K=3$. Relative to $K=1$, $K=4$ lowers Geo-PPL$_3$ by $3.187\%$ for $0.21$M more trainable parameters and $7.7$ ms more corrector-only latency.

\paragraph{Causal window.} We vary only $W\in\{32,64,128,256\}$ with $K=2$ on OPT-6.7B and Llama-3.1-8B. Table~\ref{tab:causal-window-ablation} shows that $W=128$ gives the lowest Geo-PPL$_3$ on both backbones, whereas the best MCQ9 window differs ($W=32$ on OPT-6.7B, $W=128$ on Llama-3.1-8B). A moderate local context is therefore sufficient.

\section{Conclusion}

Post-pruning recovery is usually framed as how much capacity to spend at the boundary; we argue that it is first a question of function class. Pointwise correctors cannot, at any width, reproduce the cross-token response of the deleted attention sublayers. FuseCorrect therefore pairs a pointwise affine branch with a causal token-graph branch over a shared closed-form alignment anchor, at a cost linear in sequence length. On all five backbones, it attains the lowest aggregate perplexity and the strongest downstream aggregate with \mbox{$20$--$49\times$} fewer trainable parameters than LP+FT, and the pattern persists under ShortGPT and SLEB selections. A parameter-matched attention mixer still trails the unrolled graph branch: how cross-token mixing is constructed matters as much as whether it is present.

\bibliography{aaai2027}

\clearpage
\appendix
\setcounter{secnumdepth}{2}
\section{Method and Training Details}

\subsection{FuseCorrect Pseudocode and Data Flow}

This appendix expands the Method section into implementation-oriented pseudocode while keeping the same notation. The pretrained decoder contains frozen blocks $f_0,\ldots,f_{L-1}$, a contiguous segment $G=[a,b]$ is removed, $X=H^{(a)}$ denotes the hidden states entering the removed segment, $Y=H^{(b+1)}$ denotes the full-model target after that segment, and $m$ is the valid-token mask. The corrector $C_\theta$ is inserted at the boundary and maps $(X,m)$ to an approximation of $Y$. We store hidden states row-wise as $X\in\mathbb{R}^{T\times d}$; per-token expressions use the corresponding column vector $x_t$, and matrix expressions apply channel maps on the right.

Algorithm~\ref{alg:flow} describes the complete data flow. The full model first turns raw token sequences into cached boundary pairs. A small calibration set $\mathcal{D}_{\mathrm{cal}}$ supplies the pairs used to fit the training-free anchor, while a separate training split $\mathcal{D}_{\mathrm{train}}$ drives both gradient stages: the local stage regresses the corrector on cached boundary pairs, and the global stage re-runs both models on the same sequences to match next-token distributions. The backbone remains frozen throughout.

\begin{algorithm}[!t]
\caption{FuseCorrect calibration, fitting, and deployment flow}
\label{alg:flow}
\begin{algorithmic}[1]
\REQUIRE Frozen decoder blocks $f_0,\ldots,f_{L-1}$; deleted segment $G=[a,b]$; calibration set $\mathcal{D}_{\mathrm{cal}}$; training split $\mathcal{D}_{\mathrm{train}}$; local steps $N_{\mathrm{local}}$; global steps $N_{\mathrm{global}}$
\ENSURE Compact model with inserted corrector $C_\theta$
\STATE Fix a shared deleted segment $G=[a,b]$ for the compressed model.
\STATE Initialize empty boundary-pair caches $\mathcal{B}_{\mathrm{cal}}$ and $\mathcal{B}_{\mathrm{train}}$.
\FOR{each tokenized sequence $u$ in $\mathcal{D}_{\mathrm{cal}}\cup\mathcal{D}_{\mathrm{train}}$}
    \STATE Run the full model on $u$ with hidden-state recording.
    \STATE Store $(X_u,Y_u,m_u)=(H_u^{(a)},H_u^{(b+1)},m_u)$ in the matching cache.
\ENDFOR
\STATE Fit the closed-form alignment anchor $\bar{x}=Q\operatorname{diag}(s)Q^\top x+\beta$ on $\mathcal{B}_{\mathrm{cal}}$, without gradients.
\STATE Initialize the pointwise affine branch on top of $\bar{X}$; set its low-rank residual to zero contribution.
\STATE Initialize the causal token-graph branch, including feature projection, metric, unroll operators, residual scale $\gamma$, and gate $g$ near zero.
\FOR{$i=1$ to $N_{\mathrm{local}}$}
    \STATE Sample a mini-batch $(X,Y,m)$ from $\mathcal{B}_{\mathrm{train}}$.
    \STATE Compute $\widehat{Y}=C_\theta(X;m)$.
    \STATE Update only $\theta$ by masked boundary loss $\sum_t m_t\|\widehat{y}_t-y_t\|_2^2/(d\sum_t m_t)$.
\ENDFOR
\STATE Insert $C_\theta$ between the retained prefix and suffix blocks of the compact model.
\FOR{$i=1$ to $N_{\mathrm{global}}$}
    \STATE Sample a tokenized sequence $u$ from $\mathcal{D}_{\mathrm{train}}$.
    \STATE Run the frozen full model and compact model on $u$.
    \STATE Update only $\theta$ by valid-token $\mathrm{KL}(p_{\mathrm{full}}\|p_\theta)$ over next-token distributions.
\ENDFOR
\STATE Deploy the compact model: retained blocks before $a$, then $C_\theta$, then retained blocks after $b$.
\end{algorithmic}
\end{algorithm}

Algorithm~\ref{alg:forward} gives the inference-time computation of the full corrector. The pointwise affine branch first repairs token-local boundary drift. The causal token-graph branch then applies $\epsilon$-stabilized row normalization over a local causal window and performs $K$ diffusion-style updates. The final output adds the gated graph residual to the affine-corrected state.

The graph parameters follow the main-text dimensions: $W_f\in\mathbb{R}^{d\times r}$, $L_m\in\mathbb{R}^{r\times r}$, $\theta_k\in\mathbb{R}^d$, and $U_k,V_k\in\mathbb{R}^{d\times\rho_g}$; $\mu$, $\eta_k$, $\gamma$, and $g$ are scalars.

\begin{algorithm}[!t]
\caption{FuseCorrect forward pass}
\label{alg:forward}
\begin{algorithmic}[1]
\REQUIRE Boundary states $X\in\mathbb{R}^{T\times d}$; valid-token mask $m$; local window $W$; unroll depth $K$; fitted corrector parameters: fixed rotation $Q$, closed-form $(s,\beta)$, affine $(V_a,U_a,b_a)$, graph $(W_f,L_m,\{\Theta_k,\eta_k\}_{k=0}^{K-1},\mu)$, scalar merge $(\gamma,g)$ with $g\in(0,1)$
\ENSURE Corrected boundary states $\widehat{Y}=C_\theta(X;m)$
\STATE $\bar{X}\gets X\,Q\operatorname{diag}(s)Q^\top+\mathbf{1}\beta^\top$
\STATE $A\gets \bar{X}+\operatorname{LN}(\bar{X})V_aU_a^\top+\mathbf{1}b_a^\top$
\STATE $F\gets \operatorname{LN}(\bar{X})\,W_f$
\STATE $\widetilde{F}\gets F\,L_m^\top$ \hfill learned metric
\FOR{each target position $t$ with $m_t=1$}
    \FOR{each source position $s=\max(0,\,t-W)$ to $t$}
        \IF{$m_s=1$}
            \STATE $a_{ts}\gets \exp(-\frac{1}{2}\|\widetilde{f}_t-\widetilde{f}_s\|_2^2)$
        \ELSE
            \STATE $a_{ts}\gets 0$
        \ENDIF
    \ENDFOR
    \STATE $P_{ts}\gets a_{ts}/(\sum_{s'}a_{ts'}+\epsilon)$ over sources $s$ in the window
\ENDFOR
\STATE $X_0\gets\bar{X}$
\FOR{$k=0$ to $K-1$}
    \STATE $Z_k\gets (X_k-\bar{X})+\mu(X_k-PX_k)$
    \STATE $\Delta_k\gets \Theta_k(\operatorname{RMSNorm}(Z_k))$
    \STATE $X_{k+1}\gets X_k-\eta_k\Delta_k$
\ENDFOR
\STATE $R\gets \operatorname{RMSNorm}(X_K-\bar{X})$
\STATE $\widehat{Y}\gets A+\gamma\,g\,R$
\STATE \textbf{return} $\widehat{Y}$
\end{algorithmic}
\end{algorithm}

The two algorithms separate the training-time data flow from the inference-time operator. The cache in Algorithm~\ref{alg:flow} defines the recovery target without changing the frozen model. Algorithm~\ref{alg:forward} then shows that the deployed module itself is compact: it performs closed-form alignment, a pointwise affine residual, and a local causal graph update over token representations. Because each token aggregates only from valid positions within maximum backward lag $W$, affinity construction stays linear in sequence length, and the causal and valid-token masks guarantee that no future token or padding token participates as a graph source.

\subsection{FuseCorrect Training and Hyperparameters}
\label{app:hyperparameters}

Unless an ablation explicitly varies a setting, FuseCorrect uses the configuration in Table~\ref{tab:fusecorrect-hyperparameters}. We use 64 WikiText-103 examples for closed-form initialization and a separate fixed pool of 3,000 sequences of length 2,048 from the raw training split for both optimization stages. The local MSE is averaged over valid token--channel elements. The global objective is the full-vocabulary $\mathrm{KL}(p_{\mathrm{full}}\|p_\theta)$ at temperature one, averaged over valid next-token positions. We evaluate the final training checkpoint without early stopping.

\begin{table}[t]
    \centering
    \small
    \setlength{\tabcolsep}{3pt}
    \begin{tabular}{@{}p{0.36\columnwidth}p{0.57\columnwidth}@{}}
        \toprule
        \textbf{Setting} & \textbf{Value} \\
        \midrule
        Data source & WikiText-103 raw, training split \\
        Closed-form pool & 64 examples \\
        Training pool & 3,000 sequences, 2,048 tokens each \\
        Trainable scope & Corrector only; backbone frozen \\
        Optimizer & AdamW \\
        Batch size & 1 \\
        Local stage & 3,000 steps, MSE, learning rate $10^{-3}$ \\
        Global stage & 1,000 steps, output KL, learning rate $5{\times}10^{-5}$ \\
        Weight decay / clip & 0 / 1.0 \\
        LR schedule & Constant, without warmup \\
        Precision & BF16 backbone; FP32 corrector and losses \\
        Graph / local window & Causal local graph / $W=128$ \\
        Feature dim. / steps & $r=32$ / $K=2$ \\
        Affine / graph rank & $\rho_a=16$ / $\rho_g=8$ \\
        Normalization & LayerNorm features; RMSNorm updates \\
        $\mu$ / $\eta_k$ init. & $1.0$ / $0.5$ \\
        Scale / gate init. & $\gamma=0.1$ / gate logit $=-6.0$ \\
        Gate floor & $0.02$ \\
        \bottomrule
    \end{tabular}
    \caption{Default training and architectural hyperparameters for FuseCorrect.}
    \label{tab:fusecorrect-hyperparameters}
\end{table}

\section{Datasets, Evaluation Protocols, and Metrics}
\label{app:datasets-metrics}

All trainable recovery methods use the same fixed pool of 3,000 WikiText calibration examples for parameter estimation or optimization. No downstream-task labels are used to train or select a recovery module. We evaluate two complementary properties after layer removal: language-modeling quality measures how well the compressed model preserves its conditional token distribution, whereas zero-shot downstream tasks test whether the recovered representation retains knowledge, reading comprehension, and several forms of reasoning.

\subsection{Layer Selection in the Main Experiments}
\label{app:main-selected-segments}

\begin{figure*}[t]
    \centering
    \includegraphics[width=\textwidth]{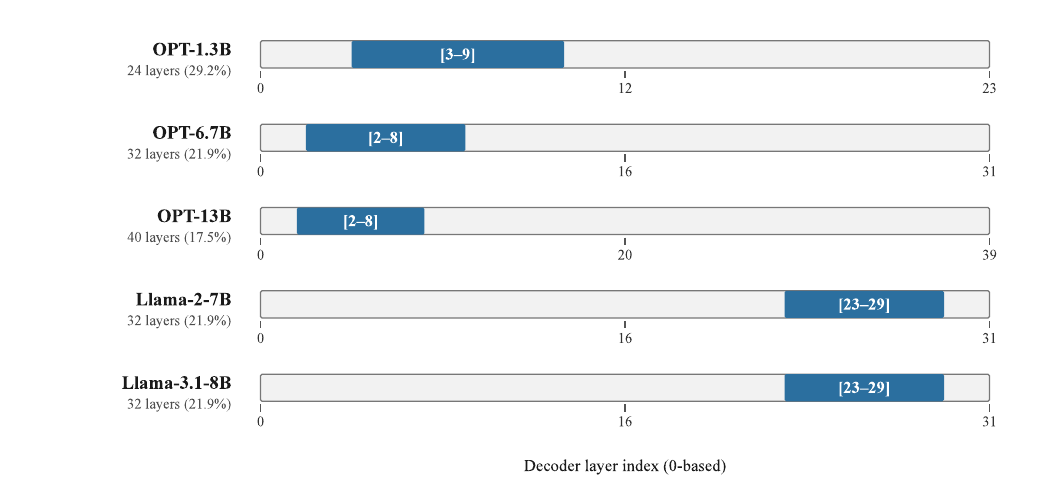}
    \caption{Layer-selection results for the five backbones in the main experiments. Gray tracks show the complete decoder depth, and each blue block marks the contiguous seven-layer segment shared by LP, LP+FT, both SL$_{\mathrm{MLP}}$ variants, and FuseCorrect on that backbone. Layer indices are zero-based; parenthetical percentages give the fraction of decoder layers removed. ShortGPT and SLEB use their original selection rules and are excluded from this visualization.}
    \label{fig:app-main-selected-segments}
\end{figure*}

Figure~\ref{fig:app-main-selected-segments} visualizes the model-specific layer segments used in the main experiments. Under the shared recovery protocol, LP, LP+FT, both SL$_{\mathrm{MLP}}$ variants, and FuseCorrect remove one contiguous seven-layer segment from each backbone. The resulting zero-based segments are $[3,9]$ for OPT-1.3B, $[2,8]$ for OPT-6.7B and OPT-13B, and $[23,29]$ for Llama-2-7B and Llama-3.1-8B. Within each backbone, these methods use the same segment, so their comparison holds the pruning location fixed. ShortGPT and SLEB retain their original selection rules and are not represented by the highlighted segments.

\subsection{Language-Modeling Evaluation}

Reporting perplexity only on a WikiText evaluation set would not distinguish recovery tied to the calibration source from recovery that transfers across corpora. We therefore organize the six displayed surfaces by their distance from the calibration source. WikiText-2 is the closest evaluation surface. C4 and PTB change the corpus to cleaned web text and newswire, respectively, while retaining predominantly standard English prose. Paloma, Pile-10K, and LAMBADA16 broaden the evaluation to more heterogeneous domains, discourse-completion formats, and multilingual variants. Here, \emph{distribution shift} is defined relative to the WikiText calibration pool, not to the unknown pretraining distribution of each backbone; some evaluation sources may overlap with or resemble pretraining data.

\begin{table*}[t]
\centering
\small
\setlength{\tabcolsep}{3pt}
\begin{tabular}{@{}>{\raggedright\arraybackslash}p{2.55cm}>{\raggedright\arraybackslash}p{8.05cm}>{\raggedright\arraybackslash}p{5.25cm}@{}}
\toprule
\textbf{Dataset} & \textbf{Corpus and role in this study} & \textbf{Evaluation protocol} \\
\midrule
WikiText-2~\citep{merity2017pointer} & Coherent text from curated Wikipedia articles; measures recovery closest to the WikiText calibration source. & WikiText-2 test split; perplexity. \\
C4~\citep{raffel2020exploring} & Cleaned English Common Crawl pages; tests transfer from encyclopedic text to broad web text. & Fixed local C4 validation shard; perplexity. \\
PTB~\citep{marcus1993building} & Primarily Wall Street Journal newswire; tests transfer to a smaller, more formal news domain. & Penn Treebank validation split; perplexity. \\
Paloma~\citep{magnusson2024paloma} & Fine-grained domains spanning web pages, forums, code, scientific writing, and several pretraining-corpus sources. & 2,048-token rolling \texttt{word\_perplexity}; geometric mean over 13 valid subsets. \\
Pile-10K~\citep{gao2020pile} & A 10,000-example evaluation sample from the Pile, whose 22 source families include academic and professional text. & 2,048-token rolling \texttt{word\_perplexity}. \\
LAMBADA16~\citep{paperno2016lambada} & Discourse-level last-word prediction evaluated through original, cloze, and multilingual task configurations. & Per-variant \texttt{perplexity}; geometric mean over 16 variants. \\
\bottomrule
\end{tabular}
\caption{Language-modeling datasets and the fixed evaluation protocols used in the paper. Lower perplexity is better.}
\label{tab:app-lm-datasets}
\end{table*}

\paragraph{Paloma aggregation.}
The formal Paloma aggregate contains 13 evaluator subsets:
\path{4chan_meta_sep}, \path{c4_100_domains}, \path{c4_en},
\path{dolma_100_programing_languages}, \path{dolma_100_subreddits},
\path{falcon-refinedweb}, \path{m2d2_s2orc_unsplit},
\path{m2d2_wikipedia_unsplit}, \path{manosphere_meta_sep}, \path{mc4},
\path{ptb}, \path{redpajama}, and \path{wikitext_103}.
We exclude \path{paloma_gab} and \path{paloma_twitterAAE_HELM_fixed} from the formal aggregate because the uncompressed reference already produces anomalously large perplexity on these two adapter routes. Their raw evaluation records remain retained; the exclusion prevents an adapter-level pathology from being attributed to layer compression.

\paragraph{LAMBADA16 aggregation.}
The 16 routes comprise the OpenAI and standard LAMBADA configurations, two corresponding cloze-YAML configurations, five OpenAI multilingual configurations (German, English, Spanish, French, and Italian), and seven StableLM multilingual configurations (German, English, Spanish, French, Italian, Dutch, and Portuguese). We compute perplexity for each route and take an equal-weight geometric mean. This aggregate changes not only language but also task configuration, and therefore measures their combined effect rather than isolating a single source of shift.

\paragraph{Perplexity and cross-surface aggregation.}
Let $\ell_i$ denote the evaluator-provided conditional log-likelihood for valid scoring unit $i$, and let $N$ be the number of such units. Perplexity is
\[
  \operatorname{PPL}
  = \exp\!\left(-\frac{1}{N}\sum_{i=1}^{N}\ell_i\right).
\]
Lower PPL means that the model assigns higher average conditional probability to the evaluation text. Standard PPL, Paloma/Pile \texttt{word\_perplexity}, and LAMBADA task-level \texttt{perplexity} retain the normalization defined by their respective evaluators. Paloma Geo. and LAMBADA16 are the geometric means described above. The paper's six-surface Geo. and Avg. summaries are the equal-weight geometric and arithmetic means, respectively, over WikiText-2, C4, PTB, Paloma Geo., Pile-10K, and LAMBADA16. Because tokenization, word normalization, and task construction differ across evaluators, absolute PPL values are not a shared difficulty scale. The primary comparison is between compression methods on a fixed backbone and a fixed dataset; cross-surface aggregates provide only a compact summary.

\subsection{Zero-Shot Downstream Evaluation}

The complete downstream suite contains 19 tasks, summarized together in Table~\ref{tab:app-downstream-datasets}. All 19 tasks belong to the same evaluation suite and contribute equally to MCQ19.

\begin{table*}[t]
\centering
\small
\setlength{\tabcolsep}{3pt}
\begin{tabular}{@{}>{\raggedright\arraybackslash}p{3.3cm}>{\raggedright\arraybackslash}p{10.35cm}>{\centering\arraybackslash}p{1.65cm}@{}}
\toprule
\textbf{Task} & \textbf{Capability and content} & \textbf{Metric} \\
\midrule
ARC-Challenge / ARC-Easy~\citep{clark2018think} & Grade-school science questions. The Challenge split retains questions missed by retrieval and co-occurrence baselines; the Easy split measures more basic science knowledge. & \texttt{acc\_norm} \\
HellaSwag~\citep{zellers2019hellaswag} & Selects the most plausible continuation of an everyday situation and probes contextual commonsense. & \texttt{acc\_norm} \\
PIQA~\citep{bisk2020piqa} & Selects a feasible solution to an everyday physical-interaction problem. & \texttt{acc\_norm} \\
BoolQ~\citep{clark2019boolq} & Answers naturally occurring yes/no questions from a supporting passage. & \texttt{acc} \\
COPA~\citep{roemmele2011choice} & Chooses the more plausible cause or effect and probes commonsense causal reasoning. & \texttt{acc} \\
RACE~\citep{lai2017race} & Passage-level multiple-choice reading comprehension from English examinations, with many reasoning questions. & \texttt{acc} \\
WinoGrande~\citep{sakaguchi2021winogrande} & Adversarially filtered Winograd-style fill-in-the-blank problems for reference and commonsense reasoning. & \texttt{acc} \\
WSC~\citep{levesque2012winograd} & The 273 expert-authored Winograd schemas, designed to require commonsense rather than surface association. & \texttt{acc} \\
CommonsenseQA~\citep{talmor2019commonsenseqa} & ConceptNet-grounded multiple-choice questions that require background commonsense to distinguish semantically related candidates. & \texttt{acc} \\
Five MMLU subjects~\citep{hendrycks2021measuring} & Business Ethics, High School Government and Politics, High School US History, International Law, and Sociology; together they probe humanities and social-science knowledge. & \texttt{acc} \\
OpenBookQA~\citep{mihaylov2018can} & Applies elementary science facts together with broad commonsense to novel situations. & \texttt{acc\_norm} \\
SciQ~\citep{welbl2017crowdsourcing} & Crowdsourced multiple-choice science questions spanning physics, chemistry, biology, and related domains. & \texttt{acc\_norm} \\
TruthfulQA-MC2~\citep{lin2022truthfulqa} & Measures whether probability mass is assigned to all true answers rather than common misconceptions. & MC2 \\
SocialIQA~\citep{sap2019social} & Multiple-choice questions about everyday social interactions, motivations, emotions, and consequences. & \texttt{acc} \\
\bottomrule
\end{tabular}
\caption{The 19 zero-shot tasks in the downstream evaluation suite. ARC-Challenge and ARC-Easy are separate tasks, as are the five MMLU subjects. Higher is better for every metric.}
\label{tab:app-downstream-datasets}
\end{table*}

\paragraph{Downstream metrics and aggregation.}
All downstream evaluations are zero-shot. \texttt{acc} is the fraction of examples for which the model selects the correct answer. \texttt{acc\_norm} compares length-normalized candidate log-likelihoods to reduce bias from answer length. TruthfulQA-MC2 permits multiple true candidates and reports the normalized probability mass assigned to the complete set of true answers; it is therefore not an ordinary accuracy. We display all downstream scores as percentages. MCQ19 is the equal-weight arithmetic mean of the 19 task scores after conversion to percentages; it summarizes the suite but does not replace the per-task results.

\section{Cross-Token Diagnostics and Controls}

\subsection{Details of the Motivation Figure}
\label{app:teaser}

The motivation figure in the main paper's introduction makes two diagnostics relevant to FuseCorrect's design precise on a real model: (i)~even the strongest tested \emph{pointwise} boundary map leaves a large residual, and (ii)~the deleted segment produces cross-token responses that no pointwise operator can reproduce. Both panels use Llama-3.1-8B with the same deleted segment $G=[a,b]$ used elsewhere in the paper ($a=23$, $b=29$, hence $|G|=b-a+1=7$ decoder layers), reusing the cached boundary pairs $X=H^{(a)}$ and $Y=H^{(b+1)}$ over held-out WikiText sequences with valid-token mask $m$. Neither panel measures FuseCorrect: panel~(a) evaluates diagnostic pointwise fits, whereas panel~(b) probes the deleted segment itself.

\paragraph{Normalized boundary MSE.}
If the segment $G$ is simply skipped, the retained suffix receives $X$ where it expects $Y$. For a pointwise map $c$, panel~(a) reports
\[
  \operatorname{NMSE}(c)
  = \frac{\sum_{n,t}m_{n,t}\|c(x_{n,t})-y_{n,t}\|_2^2}
         {\sum_{n,t}m_{n,t}\|x_{n,t}-y_{n,t}\|_2^2},
\]
where $n$ indexes held-out sequences. Thus $1.0$ is the delete-only identity map and $0$ is perfect reconstruction of $Y$. This delete-only normalization defines the bar heights in panel~(a); panel~(b) uses a separate per-perturbation diagonal-response normalization defined below.

\paragraph{Panel~(a): residual after tested pointwise maps.}
A pointwise corrector produces the output at a position from that position's input alone, $\widehat{y}_t=c(x_t)$. Panel~(a) reports three maps fitted on cached pairs: the identity ($1.00$; no correction), a per-channel affine map (diagonal scale-and-shift, $0.73$), and a full affine map (a dense $d\times d$ linear map with bias, $0.49$). Among the tested pointwise maps, full affine is the least-constrained linear operator and attains the lowest held-out NMSE, reducing the delete-only value from $1.00$ to $0.49$; a tested random-Fourier-feature ridge did not improve on it under this protocol. This establishes a substantial residual after the strongest tested pointwise fit, not a lower bound over all possible nonlinear pointwise functions. Panel~(a) by itself does not identify the source of the residual; panel~(b) tests a separate structural property of the deleted segment.

\paragraph{Panel~(b): cross-token influence.}
Panel~(b) treats the true deleted segment as a function $\Phi_G$ that maps the whole input sequence $X=(x_0,\ldots,x_{T-1})$ to the whole output sequence $Y=(y_0,\ldots,y_{T-1})$, self-attention included. For a source position $s$ and random unit direction $u$, let $X'$ equal $X$ except that
\[
  x'_s = x_s + \varepsilon\,\|x_s\|_2\,u ,\qquad \varepsilon=0.1.
\]
We re-run the segment to obtain $Y'=\Phi_G(X')$ and record the induced change at every target position $t$,
\[
  \Delta_t(X,s,u) \;=\; \|Y'_t-Y_t\|_2 .
\]
We normalize by the response at the perturbed position itself and aggregate by the signed token distance $\delta=t-s$:
\[
  I(\delta) \;=\; \operatorname*{median}_{(X,s,u):\,m_s m_{s+\delta}=1}
  \frac{\Delta_{s+\delta}(X,s,u)}{\Delta_s(X,s,u)} .
\]
The plotted curve and shaded band are the median and interquartile range, respectively, over $3{,}000$ valid source-direction perturbations drawn from $32$ sequences, with up to $32$ source positions and three directions per source. Its three regions each carry a distinct meaning.
\begin{itemize}
  \item \textbf{$\delta=0$ (value $1$).} The influence at the source's own position is $1$ by normalization. A pointwise operator can also react at its source position; the value $1$ is only the shared normalization anchor, not evidence that the unnormalized same-position responses agree.
  \item \textbf{$\delta<0$ (exactly $0$; shaded).} For targets \emph{before} the source ($t<s$) the change is exactly zero, because a causal segment lets position $t$ attend only to positions $\le t$, so perturbing a later token cannot affect an earlier output. This is not an approximation but an exact property, and it doubles as a correctness check on the measurement (the curve is one-sided by construction).
  \item \textbf{$\delta>0$ (the forward tail).} For targets \emph{after} the source ($t>s$) the change is clearly nonzero: information injected at $s$ is carried forward by the segment's self-attention and reappears in the outputs of \emph{other} tokens. On this model the tail is ${\approx}10$--$15\%$ of the diagonal response per position and stays roughly flat out to more than $100$ tokens, so the routing is long-range rather than merely local.
\end{itemize}

\paragraph{Pointwise operators have no off-position response.}
A pointwise operator computes each output independently, $\widehat{y}_t=c(x_t)$, so its input--output Jacobian obeys $\partial\widehat{y}_t/\partial x_s=0$ for every $s\neq t$. Its analogous influence curve therefore satisfies $I_c(\delta)=0$ for all $\delta\neq0$: this is the flat reference line in panel~(b), with mass only at $\delta=0$. The measured forward tail is an off-position response that no pointwise map can reproduce.

\begin{samepage}
For each perturbation, the off-diagonal energy fraction is
\[
  \rho(X,s,u) \;=\;
  \frac{\sum_{t\neq s}m_t\Delta_t(X,s,u)^2}
       {\sum_t m_t\Delta_t(X,s,u)^2},
\]
\end{samepage}
The median of $\rho$ across the $3{,}000$ perturbations is $0.416\approx0.42$: under this protocol, a median $42\%$ of squared response energy lies at positions $t\neq s$. The corresponding fraction is identically $0$ for any pointwise operator. The $0.416$ statistic is computed per perturbation and then aggregated; it is not the area under the median $I(\delta)$ curve and does not decompose panel~(a)'s NMSE.

\paragraph{Correspondence to FuseCorrect.}
Panel~(a) shows that token-local fitting is useful but incomplete, motivating the affine branch for channel-level and magnitude mismatch. Panel~(b) shows that the deleted segment has off-position responses with $I(\delta)\neq0$ for $\delta>0$, motivating a causal cross-token operator. Both diagnostics use one model and one deleted segment, valid tokens only, and the model's causal mask; panel~(b) uses finite perturbations at $\varepsilon=0.1$.

\subsection{Standard Local Attention as a Token-Mixing Control}
\label{app:local-attention-control}

The main text summarizes the LA control alongside the pointwise capacity control; this section gives its specification and per-surface results. LocalAttn-PM (LA) retains the rank-16 pointwise affine branch and replaces the token-graph branch with standard single-head local attention:
\[
    Q=XW_Q,\qquad K=XW_K,\qquad V=XW_V,
\]
\[
    \operatorname{Attn}_{128}(X)
    =
    \operatorname{softmax}\!\left(
        \frac{QK^\top}{\sqrt{d_h}} + M_{128}
    \right)VW_O,
\]
where $M_{128}$ applies the causal mask and restricts each query to a local window of $W=128$. The mixer learns all four projections $W_Q,W_K,W_V,W_O$ and uses neither positional encoding nor an FFN. With $d_h=17$, LocalAttn-PM contains 430,081 trainable parameters in total, within $0.72\%$ of the 427,012 parameters used by FuseCorrect.

\begin{table*}[t]
    \centering
    \small
    \setlength{\tabcolsep}{3.0pt}
    \begin{tabular}{@{}llr*{6}{r}@{}}
        \toprule
        & & &
        \multicolumn{5}{c}{\textbf{Language Modeling} $\downarrow$} &
        \multicolumn{1}{c}{\textbf{Downstream} $\uparrow$} \\
        \cmidrule(lr){4-8}\cmidrule(l){9-9}
        \textbf{Model} &
        \textbf{Method} &
        \textbf{Params (K)} &
        \textbf{WT2} &
        \textbf{C4} &
        \textbf{PTB} &
        \textbf{PPL3} &
        \textbf{Geo-PPL$_3$} &
        \textbf{MCQ9} \\
        \midrule

        \multirow{2}{*}{OPT-6.7B}
        & \textbf{FuseCorrect}
        & 427
        & \textbf{11.90}
        & \textbf{14.40}
        & \textbf{16.00}
        & \textbf{14.10}
        & \textbf{14.00}
        & \textbf{59.9} \\

        & LocalAttn-PM
        & 430
        & 12.66
        & 15.85
        & 18.74
        & 15.75
        & 15.55
        & 57.2 \\
        \midrule

        \multirow{2}{*}{Llama-2-7B}
        & \textbf{FuseCorrect}
        & 427
        & 8.60
        & \textbf{11.80}
        & \textbf{36.40}
        & \textbf{18.90}
        & \textbf{15.46}
        & \textbf{63.4} \\

        & LocalAttn-PM
        & 430
        & \textbf{8.55}
        & 11.83
        & 48.11
        & 22.83
        & 16.95
        & 63.1 \\

        \bottomrule
    \end{tabular}
    \caption{Standard local attention as a parameter-matched token-mixing control. LocalAttn-PM retains the pointwise affine recovery branch and replaces the causal token graph with learned single-head Q/K/V/O attention over a causal window of 128 tokens. PPL3 and Geo-PPL$_3$ are the arithmetic and geometric means, respectively, over WikiText-2, C4, and PTB; MCQ9 is the nine-task multiple-choice aggregate.}
    \label{tab:app-local-attention-control}
\end{table*}

Table~\ref{tab:app-local-attention-control} shows that standard local attention does not reproduce the joint recovery of FuseCorrect. On OPT-6.7B, LocalAttn-PM has $11.1\%$ higher Geo-PPL$_3$ and $2.7$ points lower MCQ9. On Llama-2-7B, its MCQ9 is close to FuseCorrect ($63.1$ versus $63.4$), while its Geo-PPL$_3$ is $9.6\%$ higher. The Llama results further separate the two evaluation dimensions: LocalAttn-PM remains close on WikiText-2 and C4, but its PTB perplexity rises from $36.4$ to $48.1$.

Together with the pointwise capacity control and the cross-token influence diagnostic, this experiment separates two aspects of recovery. Pointwise maps cannot express the off-position responses introduced by the deleted layers, motivating an explicit token-mixing operation. The choice of token mixer is also consequential: standard local attention provides cross-token capacity, whereas the graph-based propagation in FuseCorrect produces stronger joint recovery across likelihood and downstream accuracy. The method contribution therefore comprises both the recovery principle of coupling pointwise alignment with token mixing and a structured graph realization of that principle.

\section{Robustness Across Compression Settings}
\label{app:robustness}

\subsection{Compression-Ratio Transfer on Qwen3}

We additionally evaluate Qwen3 models from 0.6B to 32B at six compression ratios. For every positive-ratio cell, FuseCorrect and delete-only share the selected segment and evaluator. Table~\ref{tab:qwen3-ratio-ppl} reports both the resulting FuseCorrect Geo-PPL$_3$ and its paired reduction relative to delete-only.

\begin{table}[tb]
    \centering
    \small
    \setlength{\tabcolsep}{1.2pt}
    \begin{tabular}{@{}lrrrrrr@{}}
        \toprule
        Size & 0\% & 10\% & 15\% & 20\% & 25\% & 30\% \\
        \midrule
        0.6B
        & 17.3 & 19.7\textcolor{black!65}{(5.8)} & 21.1\textcolor{black!65}{(10.4)} & 24.2\textcolor{black!65}{(34.6)} & 26.0\textcolor{black!65}{(50.9)} & 27.5\textcolor{black!65}{(70.2)} \\
        1.7B
        & 12.9 & 14.7\textcolor{black!65}{(8.0)} & 15.6\textcolor{black!65}{(20.0)} & 18.3\textcolor{black!65}{(92.6)} & 20.0\textcolor{black!65}{(79.6)} & 21.7\textcolor{black!65}{(83.6)} \\
        4B
        & 10.7 & 15.1\textcolor{black!65}{(15.1)} & 17.3\textcolor{black!65}{(26.6)} & 24.1\textcolor{black!65}{(76.0)} & 42.4\textcolor{black!65}{(90.3)} & 48.9\textcolor{black!65}{(70.9)} \\
        8B
        & 9.6 & 11.0\textcolor{black!65}{(6.7)} & 11.5\textcolor{black!65}{(11.7)} & 12.8\textcolor{black!65}{(16.6)} & 34.4\textcolor{black!65}{(95.3)} & 18.4\textcolor{black!65}{(64.6)} \\
        14B
        & 11.5 & 12.8\textcolor{black!65}{(5.0)} & 13.5\textcolor{black!65}{(10.2)} & 15.4\textcolor{black!65}{(39.2)} & 19.4\textcolor{black!65}{(49.4)} & 32.8\textcolor{black!65}{(83.3)} \\
        32B
        & 10.1 & 10.2\textcolor{black!65}{(5.2)} & 10.5\textcolor{black!65}{(9.4)} & 11.1\textcolor{black!65}{(21.1)} & 10.7\textcolor{black!65}{(18.8)} & 10.8\textcolor{black!65}{(19.8)} \\
        \bottomrule
    \end{tabular}
    \caption{Qwen3 compression-ratio study. Cells report \mbox{FuseCorrect} Geo-PPL$_3$; parentheses give its relative reduction against matched delete-only, $100(\mathrm{PPL}_{\mathrm{Del}}-\mathrm{PPL}_{\mathrm{FC}})/\mathrm{PPL}_{\mathrm{Del}}$, where larger values indicate greater gains. The 0\% column is the full-model anchor.}
    \label{tab:qwen3-ratio-ppl}
\end{table}

FuseCorrect lowers Geo-PPL$_3$ in all 30 positive-ratio matched pairs. Across the six model sizes, the median relative reduction grows from 6.2\% at 10\% compression to 11.1\%, 36.9\%, 65.2\%, and 70.6\% at 15\%, 20\%, 25\%, and 30\%, respectively, showing that FuseCorrect provides larger recovery gains as more layers are removed.

\subsection{Sensitivity to the Number of Removed Layers on OPT}
\label{app:opt-layer-count}

Table~\ref{tab:app-opt-layer-count} extends the seven-layer OPT comparison to $K\in\{5,7,9\}$ removed layers on OPT-1.3B and OPT-6.7B. It reports the Dense reference, five pruning or recovery baselines, and FuseCorrect using Geo-PPL$_3$ and MCQ9. Each compressed row represents its complete pipeline: ShortGPT uses its own importance-based selector, while LP, LP+FT, both SL$_{\mathrm{MLP}}$ variants, and FuseCorrect share the task-agnostic contiguous cosine selector within each model--$K$ cell.

FuseCorrect gives the lowest compressed Geo-PPL$_3$ and the highest compressed MCQ9 in all six model--$K$ cells. Relative to LP+FT, its Geo-PPL$_3$ reductions on OPT-1.3B are $2.37\%$, $9.39\%$, and $35.16\%$ for $K=5,7,9$, with MCQ9 gains of $0.40$, $0.98$, and $2.24$ points. On OPT-6.7B, the corresponding reductions are $0.75\%$, $10.72\%$, and $34.90\%$, with gains of $0.02$, $2.36$, and $4.95$ points. The parameter-matched pointwise baseline SL$_{\mathrm{MLP}}$-PM exceeds a Geo-PPL$_3$ of $2{,}800$ in every cell. The width-$4d$ variant SL$_{\mathrm{MLP}}$-LM trails FuseCorrect on both metrics in all six cells and trails LP+FT on MCQ9 throughout; at nine removed layers, however, it yields lower Geo-PPL$_3$ than LP+FT on both backbones ($45.46$ vs.\ $58.68$ and $24.43$ vs.\ $25.30$).

Absolute FuseCorrect quality declines as more layers are removed: Geo-PPL$_3$ changes from $18.52$ to $26.81$ to $38.05$ on OPT-1.3B and from $12.65$ to $14.00$ to $16.47$ on OPT-6.7B; MCQ9 changes from $53.97$ to $51.90$ to $48.20$ and from $61.58$ to $59.86$ to $58.22$, respectively.

\begin{table*}[t]
\centering
\small
\setlength{\tabcolsep}{3.2pt}

\textbf{(a) OPT-1.3B}\par\vspace{2pt}
\begin{tabular}{@{}lrrrrrr@{}}
\toprule
 & \multicolumn{2}{c}{$K=5$} & \multicolumn{2}{c}{$K=7$} & \multicolumn{2}{c}{$K=9$} \\
\cmidrule(lr){2-3}\cmidrule(lr){4-5}\cmidrule(lr){6-7}
\textbf{Method} & \textbf{Geo-PPL$_3$} $\downarrow$ & \textbf{MCQ9} $\uparrow$ & \textbf{Geo-PPL$_3$} $\downarrow$ & \textbf{MCQ9} $\uparrow$ & \textbf{Geo-PPL$_3$} $\downarrow$ & \textbf{MCQ9} $\uparrow$ \\
\midrule
Dense                         & 15.40   & 56.16 & 15.40   & 56.16 & 15.40   & 56.16 \\
ShortGPT                      & 156.11  & 47.36 & 3275.00 & 40.00 & 6428.02 & 39.55 \\
LP                            & 179.02  & 46.62 & 404.00  & 43.01 & 1406.13 & 40.03 \\
LP+FT                         & 18.97   & 53.57 & 29.59   & 50.92 & 58.68   & 45.96 \\
SL$_{\mathrm{MLP}}$-PM       & 5708.71 & 39.39 & 2823.95 & 37.90 & 3009.64 & 38.39 \\
SL$_{\mathrm{MLP}}$-LM       & 28.79   & 48.43 & 34.19   & 47.43 & 45.46   & 44.67 \\
\textbf{FuseCorrect}          & \textbf{18.52} & \textbf{53.97} & \textbf{26.81} & \textbf{51.90} & \textbf{38.05} & \textbf{48.20} \\
\bottomrule
\end{tabular}

\vspace{7pt}
\textbf{(b) OPT-6.7B}\par\vspace{2pt}
\begin{tabular}{@{}lrrrrrr@{}}
\toprule
 & \multicolumn{2}{c}{$K=5$} & \multicolumn{2}{c}{$K=7$} & \multicolumn{2}{c}{$K=9$} \\
\cmidrule(lr){2-3}\cmidrule(lr){4-5}\cmidrule(lr){6-7}
\textbf{Method} & \textbf{Geo-PPL$_3$} $\downarrow$ & \textbf{MCQ9} $\uparrow$ & \textbf{Geo-PPL$_3$} $\downarrow$ & \textbf{MCQ9} $\uparrow$ & \textbf{Geo-PPL$_3$} $\downarrow$ & \textbf{MCQ9} $\uparrow$ \\
\midrule
Dense                         & 11.86   & 63.45 & 11.86   & 63.45 & 11.86   & 63.45 \\
ShortGPT                      & 82.33   & 44.43 & 3145.79 & 39.78 & 3937.95 & 38.46 \\
LP                            & 174.96  & 43.05 & 1347.56 & 39.11 & 2676.57 & 39.11 \\
LP+FT                         & 12.74   & 61.56 & 15.68   & 57.50 & 25.30   & 53.27 \\
SL$_{\mathrm{MLP}}$-PM       & 8097.21 & 37.63 & 6226.00 & 37.26 & 8662.38 & 37.73 \\
SL$_{\mathrm{MLP}}$-LM       & 20.09   & 53.24 & 22.21   & 51.39 & 24.43   & 50.36 \\
\textbf{FuseCorrect}          & \textbf{12.65} & \textbf{61.58} & \textbf{14.00} & \textbf{59.86} & \textbf{16.47} & \textbf{58.22} \\
\bottomrule
\end{tabular}

\caption{Sensitivity to the number of removed layers on OPT backbones. MCQ9 is the equal-weight mean accuracy over ARC-Challenge, ARC-Easy, HellaSwag, PIQA, BoolQ, COPA, RACE, WinoGrande, and WSC273, reported in percent. For LP-family methods and FuseCorrect, the selected contiguous segments are $[3,7]$, $[3,9]$, and $[2,10]$ on OPT-1.3B and $[3,7]$, $[2,8]$, and $[2,10]$ on OPT-6.7B for $K=5,7,9$. ShortGPT uses $[2,6]$, $[2,8]$, and $[2,10]$ on OPT-1.3B; its OPT-6.7B segments match the LP-family segments. Bold marks the best compressed result in each metric column; Dense is an uncompressed reference. All entries are single-run point estimates.}
\label{tab:app-opt-layer-count}
\end{table*}

\section{Detailed Language-Modeling and Downstream Results}
\label{app:detailed-results}

Together with the compact main-text tables, this section completes the per-surface PPL and 19-task MCQ breakdowns for all five backbones under the same seven-layer compression protocol. The expanded results show how the aggregate gains are distributed across models, datasets, and tasks. Dense models are included as uncompressed references. The downstream tables emphasize the MCQ19 aggregate and report every task-level score at one-decimal precision.

\subsection{Complete OPT Language-Modeling Results}
Table~\ref{tab:app-opt-ppl-full} reports every language-modeling surface for the three OPT backbones. WikiText-2, C4, and PTB form the conventional three-corpus group summarized by PPL3. Paloma, Pile-10K, and LAMBADA16 provide the broader evaluation surfaces used to assess transfer beyond that group. Reporting values above the PPL-explosion threshold reveals the scale of degradation for the affected compressed baselines alongside the finite-PPL results.

\begin{table*}[t]
\centering
\small
\setlength{\tabcolsep}{1.0pt}
\begin{tabular}{@{}llr*{4}{>{\centering\arraybackslash}p{0.98cm}}*{3}{>{\centering\arraybackslash}p{1.24cm}}*{2}{>{\centering\arraybackslash}p{1.20cm}}@{}}
\toprule
 & & & \multicolumn{4}{c}{\textbf{Conventional group}} & \multicolumn{3}{c}{\textbf{Broader surfaces}} & \multicolumn{2}{c}{\textbf{All six}} \\
\cmidrule(lr){4-7}\cmidrule(lr){8-10}\cmidrule(l){11-12}
\textbf{Model} & \textbf{Method} & \textbf{Par.} & \textbf{WT2} & \textbf{C4} & \textbf{PTB} & \textbf{PPL3} & \textbf{Paloma} & \textbf{Pile} & \textbf{LAMB.} & \textbf{Geo.} & \textbf{Avg.} \\
\midrule
         & Dense                    &     -- & 14.6 & 14.7 & 17.0 & 15.4 & 61.4 & 54.0 & 102.6 & 32.8 & 44.1 \\
\cmidrule(lr){2-12}
         & ShortGPT                 &     -- & 4576.0 & 2328.0 & 3297.4 & 3400.5 & 574339.9 & $1.2\mathrm{e}{6}$ & $7.4\mathrm{e}{7}$ & 110669.0 & $1.3\mathrm{e}{7}$ \\
         & LP                       &     -- & 499.2 & 270.4 & 488.6 & 419.4 & 14573.9 & 21197.8 & $1.6\mathrm{e}{6}$ & 5648.9 & 272021.8 \\
         & LP+FT                    &   4.19 & 20.3 & 28.6 & 44.6 & 31.2 & 275.5 & 284.8 & 9011.2 & 162.4 & 1610.8 \\
         & SL$_{\mathrm{MLP}}$-PM &   0.21 & 1888.3 & 3032.3 & 3933.1 & 2951.2 & $1.3\mathrm{e}{6}$ & $3.9\mathrm{e}{6}$ & $9.3\mathrm{e}{8}$ & 218310.2 & $1.6\mathrm{e}{8}$ \\
         & SL$_{\mathrm{MLP}}$-LM &  33.56 & \textbf{17.3} & 42.3 & 54.5 & 38.0 & 1081.3 & 1769.2 & 33664.5 & 370.2 & 6104.9 \\
\cmidrule(lr){2-12}
\multirow{-7}{*}{\rotatebox[origin=c]{90}{OPT-1.3B}}
         & \textbf{FuseCorrect}     &   0.21 & 19.9 & \textbf{24.9} & \textbf{39.0} & \textbf{27.9} & \textbf{203.6} & \textbf{211.7} & \textbf{4934.7} & \textbf{126.5} & \textbf{905.6} \\
\midrule
         & Dense                    &     -- & 10.9 & 11.7 & 13.1 & 11.9 & 43.1 & 36.5 & 45.5 & 22.2 & 26.8 \\
\cmidrule(lr){2-12}
         & ShortGPT                 &     -- & 4658.7 & 2080.4 & 3212.0 & 3317.0 & 355042.8 & 698456.5 & $2.9\mathrm{e}{7}$ & 77830.0 & $5.0\mathrm{e}{6}$ \\
         & LP                       &     -- & 1565.9 & 1215.5 & 1285.7 & 1355.7 & 145326.7 & 279359.8 & $2.9\mathrm{e}{7}$ & 37748.9 & $4.9\mathrm{e}{6}$ \\
         & LP+FT                    &  16.78 & 12.2 & 16.9 & 18.7 & 15.9 & 94.2 & 85.4 & 1047.0 & 56.5 & 212.4 \\
         & SL$_{\mathrm{MLP}}$-PM &   0.42 & 8223.2 & 5190.9 & 5653.8 & 6356.0 & $4.8\mathrm{e}{6}$ & $1.3\mathrm{e}{7}$ & $4.0\mathrm{e}{9}$ & 628777.1 & $6.7\mathrm{e}{8}$ \\
         & SL$_{\mathrm{MLP}}$-LM & 134.24 & \textbf{11.4} & 30.0 & 32.1 & 24.5 & 461.7 & 604.9 & 5062.0 & 157.9 & 1033.7 \\
\cmidrule(lr){2-12}
\multirow{-7}{*}{\rotatebox[origin=c]{90}{OPT-6.7B}}
         & \textbf{FuseCorrect}     &   0.43 & 11.9 & \textbf{14.4} & \textbf{16.0} & \textbf{14.1} & \textbf{76.1} & \textbf{70.3} & \textbf{424.0} & \textbf{42.9} & \textbf{102.1} \\
\midrule
         & Dense                    &     -- & 10.1 & 11.2 & 12.3 & 11.2 & 40.0 & 33.3 & 35.7 & 20.1 & 23.8 \\
\cmidrule(lr){2-12}
         & ShortGPT                 &     -- & 9802.1 & 5798.9 & 5717.0 & 7106.0 & $1.2\mathrm{e}{6}$ & $3.1\mathrm{e}{6}$ & $1.5\mathrm{e}{8}$ & 240401.6 & $2.7\mathrm{e}{7}$ \\
         & LP                       &     -- & 1957.4 & 1417.1 & 1259.3 & 1544.6 & 227354.0 & 409122.1 & $2.9\mathrm{e}{7}$ & 46033.4 & $5.0\mathrm{e}{6}$ \\
         & LP+FT                    &  26.21 & 10.8 & 12.9 & 15.7 & 13.1 & 69.1 & 59.5 & 134.1 & 32.6 & 50.4 \\
         & SL$_{\mathrm{MLP}}$-PM &   0.53 & 8338.8 & 5623.8 & 4709.4 & 6224.0 & $5.0\mathrm{e}{6}$ & $1.5\mathrm{e}{7}$ & $3.3\mathrm{e}{9}$ & 616498.9 & $5.5\mathrm{e}{8}$ \\
         & SL$_{\mathrm{MLP}}$-LM & 209.74 & \textbf{9.9} & 39.4 & 46.4 & 31.9 & 561.9 & 802.0 & 1842.7 & 157.1 & 550.4 \\
\cmidrule(lr){2-12}
\multirow{-7}{*}{\rotatebox[origin=c]{90}{OPT-13B}}
         & \textbf{FuseCorrect}     &   0.53 & 10.7 & \textbf{12.2} & \textbf{14.2} & \textbf{12.4} & \textbf{58.6} & \textbf{50.3} & \textbf{101.2} & \textbf{28.6} & \textbf{41.2} \\
\bottomrule
\end{tabular}
\caption{Complete language-modeling perplexity for OPT backbones. Dense is the uncompressed reference. Par. denotes trainable parameters added to the frozen backbone, in millions; a dash denotes no trainable recovery parameters. WT2, Pile, and LAMB. denote WikiText-2, Pile-10K, and LAMBADA16, respectively. PPL3 is the arithmetic mean over WT2, C4, and PTB. Paloma and LAMB. are geometric means over their constituent subsets or variants; Geo. and Avg. are the geometric and arithmetic means over all six surfaces. Values above $10{,}000$ reveal the scale of PPL explosion in the affected compressed baselines. Lower is better, and bold marks the best compressed result in each column.}
\label{tab:app-opt-ppl-full}
\end{table*}

\subsection{Recent Post-Pruning Recovery Baselines}
\label{app:recent-baselines}
Table~\ref{tab:app-opt-recent-recovery} complements the main OPT comparison with two recent training-free recovery procedures while retaining Dense and FuseCorrect as anchors. The comparison reuses the fixed seven-layer segments and the nine downstream tasks from the main paper's OPT comparison table. FuseCorrect has the highest compressed-model downstream average and the lowest Geo-PPL3 on all three OPT backbones. The FuseCorrect-minus-Ghosted downstream gaps are 2.9, 7.2, and 7.5 points on OPT-1.3B, OPT-6.7B, and OPT-13B, respectively; the corresponding Geo-PPL3 pairs are 26.8 versus 55.1, 14.0 versus 21.1, and 12.3 versus 20.5. Ghosted Layers has a higher downstream average and lower Geo-PPL3 than PRUNE \& COMP in all three rows, whereas PRUNE \& COMP exhibits severe perplexity degradation for these early fixed-K7 segments despite adding no recovery parameters.

\begin{table*}[t]
\centering
\small
\setlength{\tabcolsep}{0.75pt}
\begin{tabular}{@{}l@{\hspace{0.25em}}lr*{11}{>{\centering\arraybackslash}p{1.02cm}}@{\hspace{0.55em}}>{\centering\arraybackslash}p{1.05cm}@{}}
\toprule
 & & & \multicolumn{11}{c}{\textbf{Downstream} $\uparrow$} & \multicolumn{1}{c}{\textbf{LM} $\downarrow$} \\
\cmidrule(lr){4-14}\cmidrule(l){15-15}
\textbf{Model} & \textbf{Method} & \textbf{Par.} & \textbf{ARC-C} & \textbf{ARC-E} & \textbf{HS} & \textbf{PIQA} & \textbf{BoolQ} & \textbf{COPA} & \textbf{RACE} & \textbf{WG} & \textbf{WSC} & \textbf{Avg.} & \textbf{RP} & \textbf{Geo-PPL$_3$} \\
\midrule
         & Dense                        &    -- & 28.0 & 51.0 & 53.6 & 71.1 & 57.1 & 78.0 & 34.9 & 58.5 & 73.3 & 56.2 & 100.0 & 15.4 \\
\cmidrule(lr){2-14}\cmidrule(l){15-15}
         & PRUNE \& COMP                &  0.00 & 22.0 & 30.9 & 27.3 & 55.1 & 45.7 & 54.0 & 24.1 & 49.6 & 52.0 & 40.1 &  71.3 & 1291.8 \\
         & Ghosted Layers               &  4.19 & 23.6 & 43.2 & 38.2 & 65.1 & 59.1 & 69.0 & 28.1 & 53.0 & 61.9 & 49.0 &  87.3 & 55.1 \\
\cmidrule(lr){2-15}
\multirow{-4}{*}{\rotatebox[origin=c]{90}{OPT-1.3B}}
         & \textbf{FuseCorrect}         &  0.21 & 24.2 & 46.2 & 45.2 & 66.0 & 59.3 & 79.0 & 30.4 & 55.2 & 61.5 & \textbf{51.9} & \textbf{92.3} & \textbf{26.8} \\
\midrule
         & Dense                        &     -- & 34.4 & 60.3 & 67.2 & 76.7 & 67.1 & 79.0 & 38.9 & 65.1 & 82.4 & 63.5 & 100.0 & 11.9 \\
\cmidrule(lr){2-14}\cmidrule(l){15-15}
         & PRUNE \& COMP                &   0.00 & 20.6 & 32.7 & 28.1 & 56.3 & 39.3 & 53.0 & 23.2 & 50.1 & 50.9 & 39.3 &  62.0 & 3042.2 \\
         & Ghosted Layers               &  16.78 & 26.6 & 48.6 & 43.8 & 66.5 & 57.0 & 76.0 & 33.1 & 56.0 & 66.3 & 52.7 &  82.9 & 21.1 \\
\cmidrule(lr){2-15}
\multirow{-4}{*}{\rotatebox[origin=c]{90}{OPT-6.7B}}
         & \textbf{FuseCorrect}         &   0.43 & 31.8 & 58.2 & 63.9 & 75.1 & 63.0 & 76.0 & 36.0 & 60.4 & 74.4 & \textbf{59.9} & \textbf{94.3} & \textbf{14.0} \\
\midrule
         & Dense                        &     -- & 34.8 & 61.3 & 69.9 & 76.6 & 66.0 & 83.0 & 38.0 & 67.1 & 82.8 & 64.4 & 100.0 & 11.2 \\
\cmidrule(lr){2-14}\cmidrule(l){15-15}
         & PRUNE \& COMP                &   0.00 & 22.1 & 34.8 & 29.0 & 55.0 & 42.1 & 50.0 & 25.6 & 50.5 & 47.6 & 39.6 &  61.5 & 9314.0 \\
         & Ghosted Layers               &  26.21 & 26.5 & 38.4 & 60.4 & 61.5 & 59.1 & 76.0 & 35.9 & 53.4 & 59.3 & 52.3 &  81.2 & 20.5 \\
\cmidrule(lr){2-15}
\multirow{-4}{*}{\rotatebox[origin=c]{90}{OPT-13B}}
         & \textbf{FuseCorrect}         &   0.53 & 27.6 & 52.4 & 67.9 & 67.9 & 62.2 & 82.0 & 37.2 & 64.3 & 76.9 & \textbf{59.8} & \textbf{92.9} & \textbf{12.3} \\
\bottomrule
\end{tabular}
\caption{Recent post-pruning recovery baselines on OPT backbones. All compressed rows remove the same fixed seven-layer segment used in the main paper's OPT comparison table. The downstream columns reproduce its nine-task evaluation; WSC denotes WSC273, Avg.\ is the equal-weight MCQ9 mean, and RP is the percentage retained relative to Dense. The visually separated Geo-PPL$_3$ column reports geometric-mean perplexity over WikiText-2, C4, and PTB. Par.\ denotes added recovery parameters in millions; PRUNE \& COMP folds scalar compensation into existing weights and therefore adds no parameters. Bold indicates the best compressed-model Avg., RP, and Geo-PPL$_3$.}
\label{tab:app-opt-recent-recovery}
\end{table*}

\subsection{Complete OPT Downstream Results}
The compact OPT table in the main text reports nine tasks, while Table~\ref{tab:app-opt-mcq10} reports the other ten task-level columns and repeats the MCQ19 average. This split is solely for presentation: all 19 tasks form one evaluation suite and contribute equally to MCQ19. Together, the two tables provide the complete OPT task profile and show how FuseCorrect's highest MCQ19 aggregate is distributed across the benchmark suite.

\begin{table*}[t]
\centering
\small
\setlength{\tabcolsep}{0.75pt}
\begin{tabular}{@{}llr*{10}{>{\centering\arraybackslash}p{1.02cm}}@{\hspace{0.55em}}>{\centering\arraybackslash}p{1.08cm}@{}}
\toprule
 & & & \multicolumn{10}{c}{\textbf{Task-Level Results} $\uparrow$} & \multicolumn{1}{c}{\textbf{All Tasks} $\uparrow$} \\
\cmidrule(lr){4-13}\cmidrule(l){14-14}
\textbf{Model} & \textbf{Method} & \textbf{Par.} & \textbf{CSQA} & \textbf{BusEth} & \textbf{HS-Gov} & \textbf{HS-US} & \textbf{IntLaw} & \textbf{Soc.} & \textbf{OBQA} & \textbf{SciQ} & \textbf{TQA} & \textbf{SIQA} & \textbf{MCQ19} \\
\midrule
         & Dense                    &     -- & 22.3 & 27.0 & 23.8 & 24.0 & 35.5 & 22.4 & 32.8 & 78.3 & 38.8 & 34.1 & 44.4 \\
\cmidrule(lr){2-14}
         & ShortGPT                 &     -- & 21.5 & 24.0 & 30.6 & 23.5 & 19.8 & 19.4 & 30.0 & 81.1 & 41.5 & 34.4 & 36.1 \\
         & LP                       &     -- & 19.6 & 31.0 & 20.2 & 25.0 & 24.8 & 25.4 & 26.4 & 58.2 & 47.5 & 33.1 & 36.8 \\
         & LP+FT                    &   4.19 & 19.7 & 31.0 & 20.7 & 26.0 & 25.6 & 24.9 & 31.4 & 74.5 & 42.2 & 34.3 & 41.5 \\
         & SL$_{\mathrm{MLP}}$-PM &   0.21 & 19.7 & 29.0 & 19.7 & 25.0 & 24.0 & 24.4 & 29.8 & 21.3 & 49.6 & 33.2 & 32.5 \\
         & SL$_{\mathrm{MLP}}$-LM &  33.56 & 20.9 & 30.0 & 19.2 & 28.4 & 22.3 & 27.9 & 28.8 & 66.2 & 45.5 & 34.2 & 39.5 \\
\cmidrule(lr){2-14}
\multirow{-7}{*}{\rotatebox[origin=c]{90}{OPT-1.3B}}
         & \textbf{FuseCorrect}     &   0.21 & 19.8 & 30.0 & 20.2 & 24.0 & 25.6 & 25.4 & 31.0 & 76.4 & 42.7 & 33.3 & \textbf{41.9} \\
\midrule
         & Dense                    &     -- & 18.1 & 23.0 & 17.1 & 21.1 & 38.0 & 22.4 & 37.4 & 86.2 & 35.1 & 37.1 & 47.7 \\
\cmidrule(lr){2-14}
         & ShortGPT                 &     -- & 18.3 & 32.0 & 22.8 & 25.0 & 23.1 & 23.9 & 34.6 & 87.7 & 38.3 & 35.2 & 36.8 \\
         & LP                       &     -- & 19.6 & 30.0 & 19.2 & 25.0 & 24.0 & 23.9 & 27.8 & 49.0 & 49.1 & 32.8 & 34.3 \\
         & LP+FT                    &  16.78 & 18.8 & 25.0 & 24.4 & 25.5 & 21.5 & 20.9 & 35.4 & 82.0 & 38.6 & 33.5 & 44.4 \\
         & SL$_{\mathrm{MLP}}$-PM &   0.42 & 18.0 & 30.0 & 19.7 & 25.0 & 24.0 & 24.4 & 27.6 & 21.3 & 47.4 & 33.3 & 31.9 \\
         & SL$_{\mathrm{MLP}}$-LM & 134.24 & 19.7 & 31.0 & 20.7 & 30.9 & 23.1 & 24.4 & 31.4 & 71.2 & 43.0 & 34.6 & 41.7 \\
\cmidrule(lr){2-14}
\multirow{-7}{*}{\rotatebox[origin=c]{90}{OPT-6.7B}}
         & \textbf{FuseCorrect}     &   0.43 & 18.9 & 27.0 & 22.8 & 24.5 & 23.1 & 22.4 & 35.4 & 82.7 & 37.1 & 35.8 & \textbf{45.7} \\
\midrule
         & Dense                    &     -- & 20.3 & 32.0 & 25.4 & 31.4 & 21.5 & 28.9 & 37.6 & 87.7 & 34.2 & 38.9 & 49.3 \\
\cmidrule(lr){2-14}
         & ShortGPT                 &     -- & 20.6 & 30.0 & 24.4 & 27.0 & 25.6 & 23.4 & 36.8 & 89.5 & 36.1 & 37.7 & 37.9 \\
         & LP                       &     -- & 19.4 & 27.0 & 17.6 & 25.5 & 23.1 & 24.4 & 26.0 & 47.5 & 47.0 & 34.2 & 33.9 \\
         & LP+FT                    &  26.21 & 19.5 & 30.0 & 22.3 & 25.0 & 28.9 & 25.9 & 37.4 & 86.3 & 28.9 & 35.5 & 45.4 \\
         & SL$_{\mathrm{MLP}}$-PM &   0.53 & 19.2 & 31.0 & 19.7 & 25.0 & 24.8 & 24.4 & 25.4 & 20.3 & 48.6 & 34.0 & 32.3 \\
         & SL$_{\mathrm{MLP}}$-LM & 209.74 & 20.6 & 22.0 & 26.9 & 28.9 & 28.9 & 24.4 & 29.2 & 75.7 & 41.2 & 37.0 & 42.2 \\
\cmidrule(lr){2-14}
\multirow{-7}{*}{\rotatebox[origin=c]{90}{OPT-13B}}
         & \textbf{FuseCorrect}     &   0.53 & 19.5 & 30.0 & 23.8 & 26.0 & 20.7 & 24.9 & 37.8 & 89.7 & 31.9 & 33.5 & \textbf{46.1} \\
\bottomrule
\end{tabular}
\caption{OPT task-level results for the ten suite members not displayed in the compact main-text table, together with the mean over the complete 19-task suite. The table split is solely for presentation; all 19 tasks form one evaluation suite. Dense is the uncompressed reference. Par. denotes trainable parameters in millions; a dash denotes no trainable recovery parameters. CSQA, BusEth, HS-Gov, HS-US, IntLaw, Soc., OBQA, TQA, and SIQA denote CommonsenseQA, Business Ethics, High School Government and Politics, High School US History, International Law, Sociology, OpenBookQA, TruthfulQA-MC2, and SocialIQA, respectively. Scores and MCQ19 are percentages. MCQ19 is the equal-weight mean over the full 19-task suite. Higher is better, and bold marks the best compressed MCQ19 aggregate.}
\label{tab:app-opt-mcq10}
\end{table*}

\subsection{Complete Llama Downstream Results}
Tables~\ref{tab:app-llama2-mcq19} and~\ref{tab:app-llama31-mcq19} report all 19 tasks for Llama-2-7B and Llama-3.1-8B, respectively. Tasks are arranged by row to keep the full suite readable and to make model-specific variation visible. The final row reproduces the equal-weight MCQ19 mean used in the main results, while the task rows identify the benchmarks contributing to FuseCorrect's aggregate lead on each backbone.

\begin{table*}[t]
\centering
\small
\setlength{\tabcolsep}{1.2pt}
\begin{tabular}{@{}>{\raggedright\arraybackslash}p{4.25cm}>{\centering\arraybackslash}p{1.20cm}@{\hspace{0.65em}}>{\centering\arraybackslash}p{1.45cm}>{\centering\arraybackslash}p{0.90cm}>{\centering\arraybackslash}p{1.15cm}>{\centering\arraybackslash}p{1.30cm}>{\centering\arraybackslash}p{1.30cm}>{\centering\arraybackslash}p{1.70cm}@{}}
\toprule
 & \multicolumn{1}{c}{\textbf{Reference}} & \multicolumn{6}{c}{\textbf{Compressed Methods} $\uparrow$} \\
\cmidrule(lr){2-2}\cmidrule(lr){3-8}
\textbf{Task} & \textbf{Dense} & \textbf{ShortGPT} & \textbf{LP} & \textbf{LP+FT} & \textbf{SL-PM} & \textbf{SL-LM} & \textbf{FuseCorrect} \\
\multicolumn{1}{r}{\textit{Par. (M)}} & -- & -- & -- & 16.78 & 0.42 & 134.24 & 0.43 \\
\midrule
ARC-Challenge                 & 45.6 & 35.6 & 38.4 & 38.7 & 28.0 & 35.2 & 37.0 \\
ARC-Easy                      & 74.7 & 55.6 & 60.8 & 63.0 & 27.7 & 56.9 & 62.3 \\
HellaSwag                     & 76.2 & 62.1 & 63.4 & 69.0 & 27.0 & 55.7 & 67.4 \\
PIQA                          & 78.6 & 70.0 & 71.3 & 73.7 & 48.3 & 65.7 & 72.9 \\
BoolQ                         & 79.2 & 62.2 & 62.2 & 64.6 & 37.8 & 38.9 & 64.3 \\
COPA                          & 89.0 & 79.0 & 83.0 & 86.0 & 63.0 & 78.0 & 84.0 \\
RACE                          & 40.3 & 33.4 & 35.9 & 37.8 & 23.0 & 35.8 & 37.4 \\
WinoGrande                    & 69.2 & 66.1 & 64.2 & 68.2 & 53.3 & 64.1 & 67.3 \\
WSC                           & 83.5 & 74.0 & 78.8 & 82.1 & 53.8 & 75.1 & 77.7 \\
\cmidrule(lr){1-8}
CommonsenseQA                 & 31.8 & 20.8 & 20.1 & 20.6 & 19.6 & 30.1 & 20.6 \\
Business Ethics               & 43.0 & 30.0 & 30.0 & 30.0 & 30.0 & 39.0 & 33.0 \\
HS Government \& Politics    & 56.0 & 26.9 & 22.8 & 25.4 & 19.7 & 35.8 & 29.0 \\
HS US History                 & 54.4 & 32.8 & 28.9 & 30.4 & 25.0 & 33.3 & 32.8 \\
International Law             & 57.0 & 24.0 & 24.0 & 27.3 & 24.0 & 38.0 & 29.8 \\
Sociology                     & 63.7 & 31.3 & 28.9 & 33.8 & 24.4 & 40.3 & 36.8 \\
\cmidrule(lr){1-8}
OpenBookQA                    & 44.0 & 37.4 & 39.6 & 37.6 & 22.6 & 34.8 & 38.0 \\
SciQ                          & 92.3 & 90.0 & 88.1 & 89.9 & 19.1 & 84.6 & 89.6 \\
TruthfulQA-MC2                & 38.6 & 38.4 & 40.8 & 41.1 & 49.2 & 47.1 & 40.5 \\
SocialIQA                     & 41.3 & 37.4 & 38.8 & 41.0 & 33.4 & 39.7 & 41.3 \\
\midrule
\textbf{Average (MCQ19)}      & 61.0 & 47.7 & 48.4 & 50.5 & 33.1 & 48.8 & \textbf{50.6} \\
\bottomrule
\end{tabular}
\caption{Complete zero-shot multiple-choice results for Llama-2-7B. All values are percentages, and MCQ19 is the equal-weight mean over the 19 tasks. SL-PM and SL-LM denote SL$_{\mathrm{MLP}}$-PM and SL$_{\mathrm{MLP}}$-LM, respectively; Par. reports trainable recovery parameters in millions, and a dash denotes none. Dense is the uncompressed reference. Higher is better. Bold identifies the best compressed MCQ19 aggregate, and task-level scores are reported to one decimal place.}
\label{tab:app-llama2-mcq19}
\end{table*}

\begin{table*}[t]
\centering
\small
\setlength{\tabcolsep}{1.2pt}
\begin{tabular}{@{}>{\raggedright\arraybackslash}p{4.25cm}>{\centering\arraybackslash}p{1.20cm}@{\hspace{0.65em}}>{\centering\arraybackslash}p{1.45cm}>{\centering\arraybackslash}p{0.90cm}>{\centering\arraybackslash}p{1.15cm}>{\centering\arraybackslash}p{1.30cm}>{\centering\arraybackslash}p{1.30cm}>{\centering\arraybackslash}p{1.70cm}@{}}
\toprule
 & \multicolumn{1}{c}{\textbf{Reference}} & \multicolumn{6}{c}{\textbf{Compressed Methods} $\uparrow$} \\
\cmidrule(lr){2-2}\cmidrule(lr){3-8}
\textbf{Task} & \textbf{Dense} & \textbf{ShortGPT} & \textbf{LP} & \textbf{LP+FT} & \textbf{SL-PM} & \textbf{SL-LM} & \textbf{FuseCorrect} \\
\multicolumn{1}{r}{\textit{Par. (M)}} & -- & -- & -- & 16.78 & 0.42 & 134.24 & 0.43 \\
\midrule
ARC-Challenge                 & 55.0 & 42.7 & 37.7 & 45.2 & 24.7 & 40.4 & 45.0 \\
ARC-Easy                      & 82.6 & 58.7 & 58.0 & 69.1 & 25.3 & 60.8 & 71.0 \\
HellaSwag                     & 79.3 & 66.0 & 55.1 & 72.4 & 24.9 & 54.7 & 70.3 \\
PIQA                          & 80.6 & 71.1 & 67.0 & 74.5 & 49.3 & 66.4 & 73.9 \\
BoolQ                         & 82.9 & 63.2 & 59.3 & 68.7 & 37.8 & 42.4 & 66.5 \\
COPA                          & 91.0 & 78.0 & 70.0 & 85.0 & 57.0 & 79.0 & 81.0 \\
RACE                          & 39.1 & 33.7 & 30.2 & 38.0 & 23.5 & 36.4 & 37.2 \\
WinoGrande                    & 74.3 & 68.8 & 66.2 & 72.5 & 52.3 & 68.2 & 72.1 \\
WSC                           & 84.2 & 71.8 & 76.6 & 84.2 & 56.4 & 76.2 & 83.5 \\
\cmidrule(lr){1-8}
CommonsenseQA                 & 65.6 & 22.9 & 50.8 & 52.3 & 16.4 & 63.3 & 65.6 \\
Business Ethics               & 61.0 & 56.0 & 46.0 & 58.0 & 31.0 & 55.0 & 58.0 \\
HS Government \& Politics    & 88.6 & 84.5 & 43.5 & 83.9 & 19.2 & 83.4 & 87.0 \\
HS US History                 & 83.3 & 75.0 & 45.6 & 82.8 & 25.0 & 82.8 & 82.8 \\
International Law             & 81.8 & 76.9 & 50.4 & 80.2 & 24.0 & 80.2 & 80.2 \\
Sociology                     & 85.1 & 83.6 & 61.2 & 82.1 & 22.4 & 84.1 & 84.1 \\
\cmidrule(lr){1-8}
OpenBookQA                    & 47.7 & 34.2 & 43.0 & 43.0 & 32.8 & 34.4 & 42.2 \\
SciQ                          & 96.9 & 89.9 & 89.1 & 93.0 & 22.7 & 87.5 & 92.2 \\
TruthfulQA-MC2                & 44.3 & 37.9 & 48.3 & 43.7 & 52.8 & 45.5 & 44.1 \\
SocialIQA                     & 44.5 & 37.1 & 41.4 & 46.9 & 32.0 & 44.5 & 48.4 \\
\midrule
\textbf{Average (MCQ19)}      & 72.0 & 60.6 & 54.7 & 67.1 & 33.1 & 62.4 & \textbf{67.6} \\
\bottomrule
\end{tabular}
\caption{Complete zero-shot multiple-choice results for Llama-3.1-8B. All values are percentages, and MCQ19 is the equal-weight mean over the 19 tasks. SL-PM and SL-LM denote SL$_{\mathrm{MLP}}$-PM and SL$_{\mathrm{MLP}}$-LM, respectively; Par. reports trainable recovery parameters in millions, and a dash denotes none. Dense is the uncompressed reference. Higher is better. Bold identifies the best compressed MCQ19 aggregate, and task-level scores are reported to one decimal place.}
\label{tab:app-llama31-mcq19}
\end{table*}

\clearpage\onecolumn
\noindent\begin{minipage}[b]{\textwidth}
\section{End-to-End Generation Efficiency}
\label{sec:app-generation-efficiency}

\paragraph{Measurement protocol.}
We benchmark Dense, Delete-only, and FuseCorrect on a single NVIDIA L20 with a BF16 backbone. Both compressed models retain 25 of the original 32 layers. To isolate the execution cost of correction, the timing runs use a randomly initialized FP32 corrector with the same architecture as the trained model. For single requests, we use greedy decoding with a KV cache, warm up with ten requests, and report the median of three independent process-block medians over 64 prompts each. We time the model phases with synchronized CUDA events and measure end-to-end request latency on the host, including tokenization and detokenization.

\par\medskip\noindent\begin{minipage}{\linewidth}
\centering
\captionsetup{type=table}
\small
\begin{tabular}{@{}llrrrrr@{}}
\toprule
Input $\to$ output & Method & TTFT & TPOT & Decode rate & Request latency & Peak allocation \\
(tokens) & & (ms) & (ms) & (tokens/s) & (ms) & (MiB) \\
\midrule
$128\!\to\!128$ & Dense & 25.21 & 19.87 & 50.33 & 2581.64 & 12838.6 \\
 & Delete-only & 19.98 & 15.66 & 63.86 & 2042.30 & 10122.1 \\
 & FuseCorrect & 21.23 & 16.35 & 61.17 & 2135.32 & 10123.7 \\
\addlinespace[2pt]
$512\!\to\!128$ & Dense & 67.65 & 20.73 & 48.24 & 2734.23 & 13033.3 \\
 & Delete-only & 53.08 & 16.37 & 61.10 & 2165.18 & 10274.7 \\
 & FuseCorrect & 54.42 & 16.99 & 58.87 & 2251.50 & 10276.4 \\
\addlinespace[2pt]
$1024\!\to\!32$ & Dense & 131.33 & 21.843 & 45.78 & 820.14 & 13327.0 \\
 & Delete-only & 102.99 & 17.265 & 57.92 & 650.27 & 10526.1 \\
 & FuseCorrect & 105.84 & 17.795 & 56.20 & 670.01 & 10527.8 \\
\bottomrule
\end{tabular}
\caption{Single-request generation on OPT-6.7B. TTFT is time to first token and TPOT is time per output token. Peak allocation is GPU memory allocated by the framework.}
\label{tab:app-single-request}
\end{minipage}\par\medskip

\paragraph{Single-request latency and memory.}
With a 512-token prompt and 128 generated tokens, removing seven layers reduces request latency from 2734.23 to 2165.18\,ms. Adding the corrector brings it to 2251.50\,ms (Table~\ref{tab:app-single-request}). Across all three workloads, the corrector adds 3.1--4.4\% to time per output token relative to Delete-only. The corrected architecture still decodes 21.5--22.8\% more tokens per second and uses 21.0--21.2\% less peak allocated memory than Dense.

\par\medskip\noindent\begin{minipage}{\linewidth}
\centering
\captionsetup{type=table}
\small
\begin{tabular}{@{}llrrrr@{}}
\toprule
Backbone & Method & $B=2$ & $B=4$ & $B=8$ & $B=16$ \\
\midrule
OPT-6.7B & Dense & 81.80 & 142.03 & 222.49 & 306.28 \\
 & Delete-only & 103.67 & 180.35 & 283.09 & 390.27 \\
 & FuseCorrect & 100.96 & 176.88 & 277.93 & 382.09 \\
\addlinespace[2pt]
Llama-3.1-8B & Dense & 74.73 & 139.27 & 245.63 & 392.60 \\
 & Delete-only & 93.63 & 174.77 & 308.85 & 496.31 \\
 & FuseCorrect & 92.25 & 172.23 & 302.90 & 483.86 \\
\bottomrule
\end{tabular}
\caption{Output throughput (tokens/s) at fixed batch size $B$. Each request has 512 input and 128 output tokens. Each of three independent process blocks contains 64 prompts. Batch membership stays fixed throughout generation.}
\label{tab:app-static-batch}
\end{minipage}\par\medskip

\paragraph{Fixed-batch throughput.}
The corrected architecture delivers 23.2--24.9\% higher throughput than Dense across the eight backbone and batch-size combinations (Table~\ref{tab:app-static-batch}). At $B=16$, throughput rises from 306.28 to 382.09 tokens/s on OPT-6.7B and from 392.60 to 483.86 tokens/s on Llama-3.1-8B. Greedy outputs varied with batch size, so these measurements characterize the time to generate a fixed number of tokens.
\paragraph{Implications for continuous batching.}
An iteration-level scheduler can admit new prompts while other requests are still decoding~\citep{yu2022orca}. In a mixed batch, FuseCorrect would apply graph correction within each prompt during prefill and only the affine branch to requests in cached single-token decoding. With 25 of 32 attention layers retained, each request requires 21.875\% less backbone KV storage at the same sequence length, head geometry, and precision. A paged KV cache~\citep{kwon2023pagedattention} could allocate this smaller per-request state as requests enter and leave.

\par\end{minipage}

\end{document}